\documentclass[letterpaper, 10 pt, journal, twoside]{IEEEtran}

\IEEEoverridecommandlockouts

\usepackage[T1]{fontenc}
\usepackage{amsmath,amssymb}
\usepackage{graphicx}
\usepackage{microtype}
\usepackage{booktabs}
\usepackage{algorithm}
\usepackage{algpseudocode}
\usepackage{array}
\usepackage{multirow}
\usepackage{cite}
\usepackage{url}
\usepackage{balance}
\usepackage{placeins}
\usepackage[hidelinks]{hyperref}

\title{WarpVox: Observation-Guided Deformable\\ Voxel Maps for Efficient TSDF Correction\\ after Loop Closure}

\author{Jixian Tang$^{1}$, Boyang Sun$^{2}$, Marc Pollefeys$^{2,3}$, and Daniel Barath$^{2}$\\[1ex]
{\normalsize $^{1}$Department of Informatics, University of Zurich, Switzerland\\
$^{2}$Computer Vision and Geometry Group, ETH Zurich, Switzerland\\
$^{3}$Microsoft Spatial AI Lab, Zurich, Switzerland}%
\thanks{\copyright~2026 IEEE. Personal use of this material is permitted. Permission from IEEE must be obtained for all other uses, in any current or future media, including reprinting/republishing this material for advertising or promotional purposes, creating new collective works, for resale or redistribution to servers or lists, or reuse of any copyrighted component of this work in other works. DOI: 10.1109/LRA.2026.3761684.}}

\begin{document}
\markboth{}{}
\maketitle

{\microtypesetup{protrusion=false,expansion=false}% abstract as before microtype
\begin{abstract}
Loop closure retroactively changes sensor poses after their range observations have been fused, leaving a truncated signed distance field (TSDF) inconsistent with the corrected trajectory. Full reintegration restores consistency by replaying the complete measurement history, at a prohibitive runtime cost that grows with the session length and is paid again at every correction. 
WarpVox instead corrects the active map without volumetric replay: projecting the current surface into keyframes re-establishes measurement -- surface correspondences; corrected poses re-express the matched samples as surface targets, a single deformation propagates the targets, and the TSDF is rebuilt around the deformed surface.
The result is a native Voxblox TSDF whose zero set follows the corrected surface and whose volumetric support, sign, and weights primarily follow the source volume; it replaces the active map, allowing fusion and subsequent loop-closure corrections to continue from the updated state. 
Across 51 loop closures on Kimera-Multi and KITTI, WarpVox stays within 0.32 percentage points of full reintegration in dataset-mean F@25 while achieving a $48\times$ mean update-time speedup on the RGB-D sequences. Compared with Kimera-PGMO, a deformation-graph mesh optimization method, WarpVox corrects the surface more accurately at F@25/F@50 and in Chamfer distance, in less than half the time.
A case study extends the same targets to Gaussian centres.

\end{abstract}}

\begin{figure*}[t]
\centering
\includegraphics[width=0.75\textwidth]{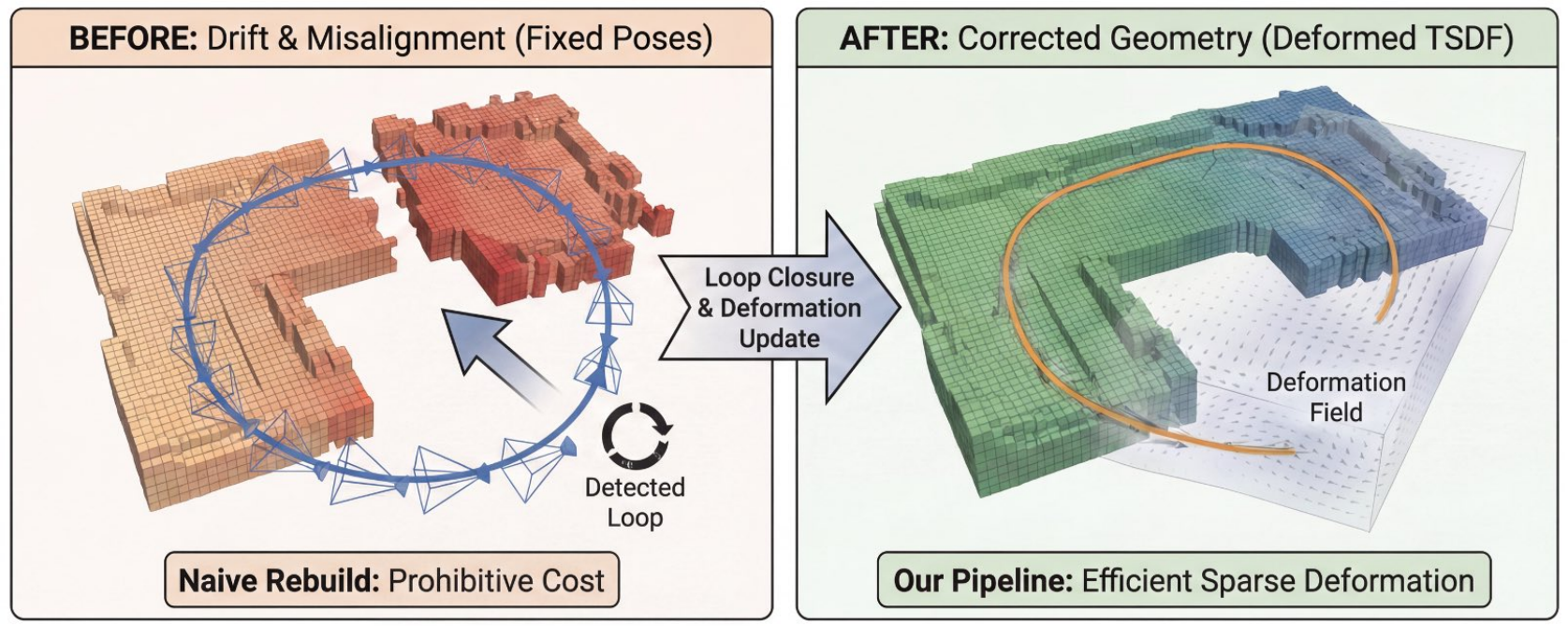}
\caption{\textbf{WarpVox corrects volumetric TSDF maps after loop closure without re-fusing raw data.} A detected loop revises the trajectory, leaving the fused map inconsistent with the revised poses. Reintegration replays every frame; WarpVox deforms the current surface and reconstructs a corrected TSDF.}
\label{fig:teaser}
\end{figure*}

\section{Introduction}
\label{sec:intro}

\IEEEPARstart{D}{ense} 3D maps support navigation, manipulation, and scene understanding in robotics and augmented reality. Truncated signed distance field (TSDF) methods~\cite{10.1145/237170.237269,newcombe2011kinectfusion} integrate range observations incrementally, and sparse volume structures~\cite{10.1145/2508363.2508374,Oleynikova_2017,vizzo2022sensors} make large-scale onboard mapping practical. These systems accept poses from an external simultaneous localization and mapping (SLAM) front-end. Loop closure and pose-graph optimization~\cite{ORBSLAM3_TRO,5979949} retroactively correct the trajectory, leaving the TSDF in the old world geometry, inconsistent with the revised poses (Fig.~\ref{fig:teaser}).

The standard remedy is to discard the map and reintegrate all $N$ range frames with corrected poses~\cite{Cramariuc_2023,kimera_pgmo}. Its $O(N|D|)$ cost, for $|D|$ measurements per frame, is paid again after every global correction and can reach minutes on long sessions. A de-integration/reintegration cycle removes and re-adds every affected frame. As a global loop closure can affect nearly the whole history, this approaches two full replay passes. Bounded schedules such as FlashFusion~\cite{han2018flashfusion} update only a limited subset online, temporarily mixing corrected and stale contributions. We target long-running online robotic mapping: consume an already fused TSDF and a revised trajectory, and return a fusion-ready TSDF without access to the complete range history.\looseness=-1

Submap methods such as Voxgraph~\cite{reijgwart2020voxgraph} avoid full replay by optimizing rigid SDF submaps, but require the map to be partitioned during fusion and leave intra-submap drift unresolved. Other approaches change the representation: non-rigid surfel SLAM~\cite{whelan2016elasticfusion} corrects its own tracking state and does not update an externally maintained TSDF; neural implicit maps~\cite{sucar2021imap,zhu2022niceslam,liso2024loopy,bruns2024neuralgraphmap} require representation-specific re-optimization. Each is a sound design; none returns a corrected TSDF to a mapper already maintaining one.

Our starting point is an invariance: a calibrated range sample expressed in its sensor frame is unchanged by a later world-frame pose correction, although its relation to the current map surface is not. WarpVox uses keyframe range measurements to rebuild projective measurement -- surface correspondences at each correction event. Re-expressing the matched samples with corrected poses yields corrected world-space surface targets by projection alone. The expensive volumetric update scales with the current map, not with the measurement history. 

WarpVox combines four stages: (i) projectively re-associate keyframe range measurements with the pre-correction surface, (ii)~compute robust targets from the corrected poses, (iii)~propagate sparse displacements through a single as-rigid-as-possible (ARAP) solve~\cite{ARAP_modeling:2007} on a quadric-error-metric (QEM) proxy, and (iv)~reconstruct a TSDF whose zero set follows the warped surface and whose observed support, sign, and weight primarily follow the source volume. At each loop closure, the corrected volume replaces the inconsistent active TSDF; Voxblox resumes fusion from the updated state until a later trajectory revision triggers the same correction procedure.\looseness=-1 

\begin{itemize}
\item An observation-derived target construction that re-associates geometrically compatible keyframe measurements with each surface point, screens them under the old poses, and combines them under the corrected poses, without volumetric replay.
\item A source-supported TSDF reconstruction that combines the warped zero set with source-derived support, sign, integration weights, and free space, returning a native Voxblox volume that replaces the active TSDF and supports continued fusion and later corrections.
\item An evaluation over 51 RGB-D and LiDAR loop closures against reintegration and mapping baselines, with comparisons against Kimera-PGMO and ElasticFusion and repeated correction with continued fusion.
\end{itemize}
\section{Related Work}
\label{sec:related}

\vspace{1mm}\noindent\textit{Volumetric mapping.}
TSDF fusion~\cite{10.1145/237170.237269,newcombe2011kinectfusion} and sparse volume structures~\cite{10.1145/2508363.2508374,Oleynikova_2017,vizzo2022sensors} enable incremental dense mapping from externally supplied poses. Wavemap~\cite{reijgwart2023wavemap} achieves state-of-the-art memory and computational efficiency through wavelet-compressed multi-resolution occupancy mapping; as an occupancy representation, it rebuilds from measurements after a trajectory revision.\looseness=-1

\vspace{1mm}\noindent\textit{Dense-map correction after loop closure.} Kintinuous~\cite{whelan2015kintinuous} deforms point-cloud slices, and ElasticFusion~\cite{whelan2016elasticfusion} deforms a surfel map within its tracking system. Maier et al.~\cite{BMVC2017_158} correct a voxel-hashed SDF after pose-graph updates by reintegrating fused RGB-D keyframes; WarpVox uses keyframe measurements only to construct deformation targets and performs no volumetric replay. Voxgraph~\cite{reijgwart2020voxgraph} optimizes rigid TSDF submaps, making correction cheap but requiring a partitioned volume and leaving intra-submap drift. Kimera-PGMO~\cite{kimera_pgmo} jointly optimizes poses and a timestamped
mesh, producing only a corrected surface, not a volume.

\vspace{1mm}\noindent\textit{Surface deformation.}
ARAP~\cite{ARAP_modeling:2007} and embedded deformation~\cite{10.1145/1276377.1276478} preserve local shape while satisfying sparse controls. DynamicFusion~\cite{7298631}, KillingFusion~\cite{8100064}, and VolumeDeform~\cite{innmann2016volumedeform} estimate continuous non-rigid scene motion. WarpVox addresses a static scene with a discrete trajectory revision:
corrected poses provide controls, propagated by a single QEM-proxy
surface deformation.

\vspace{1mm}\noindent\textit{Neural and Gaussian maps.}
Neural SLAM systems~\cite{sucar2021imap,zhu2022niceslam,10611269} optimize implicit scene representations; Loopy-SLAM~\cite{liso2024loopy} revisits that optimization after loop closure, and Neural Graph Map~\cite{bruns2024neuralgraphmap} anchors local fields to pose-graph nodes. SplaTAM~\cite{keetha2024splatam} maps with 3D Gaussians~\cite{kerbl2023gaussians}, and LoopSplat~\cite{zhu2025_loopsplat} aligns Gaussian submaps. These representations generally lack the explicit volumetric state
required by TSDF pipelines. WarpVox targets such pipelines; a
Gaussian study tests the transfer of observation-derived
targets.
\section{Method}
\label{sec:method}

WarpVox corrects an existing TSDF after
loop closure, using stored keyframe measurements and the externally
corrected trajectory. TSDF fusion forms each surface point from the range
measurements that observed it, placed by their frame poses; a loop
closure revises those poses but leaves the measurements valid in their
sensor frames. In WarpVox, Stage~1 re-associates geometrically compatible
keyframe measurements with each surface vertex; Stage~2
places them under corrected poses as observation-derived targets; Stage~3 propagates them over the surface; Stage~4
combines corrected geometry with source support, sign, weights, and
free space into a native TSDF for continued fusion.

\subsection{Problem and Correction Inputs}
\label{sec:problem}

As in Voxgraph~\cite{reijgwart2020voxgraph}, the pre-correction TSDF is
assumed locally valid: surface geometry and connectivity stay coherent in
local neighbourhoods despite global inconsistency, and severely noisy or
topologically corrupted source maps are outside our scope.\looseness=-1

\begin{figure}[t]
  \centering
  \includegraphics[width=\linewidth]{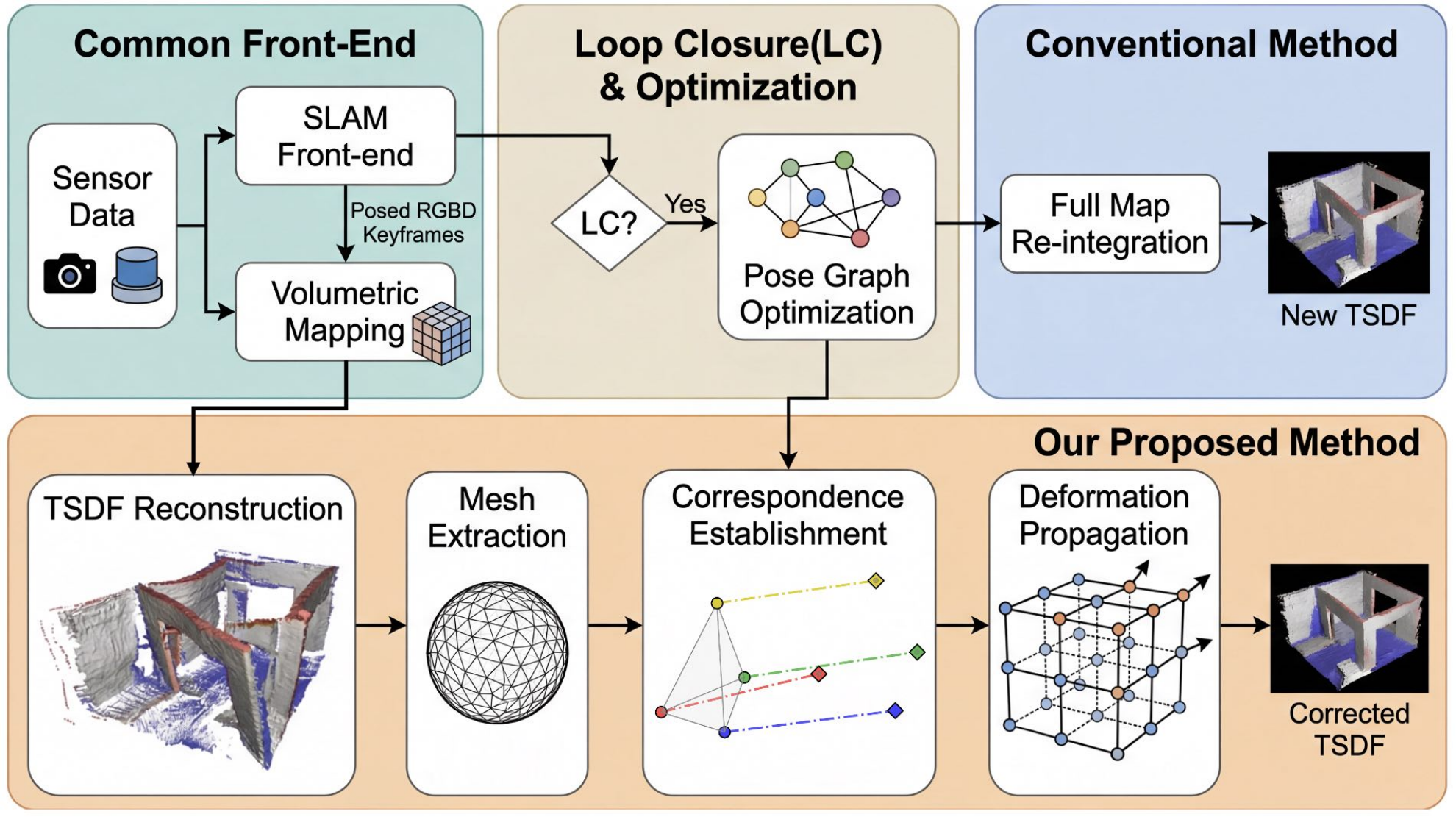}
  \caption{WarpVox extracts the current source surface from the fused TSDF, establishes projective correspondences with keyframe measurements, propagates the resulting targets through one ARAP solve per correction, and reconstructs a source-supported TSDF for continued fusion.}
  \label{fig:pipeline}
\end{figure}

\begin{figure}[t]
  \centering
  \begin{minipage}[t]{0.486\columnwidth}
    \centering
    \includegraphics[width=\linewidth]{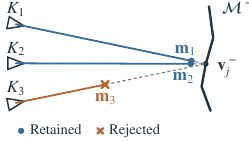}
    \caption{Stage~1: association of keyframe observations.}
    \label{fig:mech_assoc}
  \end{minipage}\hfill
  \begin{minipage}[t]{0.486\columnwidth}
    \centering
    \includegraphics[width=\linewidth]{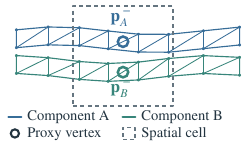}
    \caption{Stage~3: one proxy vertex per (cell, component) pair.}
    \label{fig:mech_cluster}
  \end{minipage}
\end{figure}

\begin{figure}[t]
  \centering
  \includegraphics[width=0.764\columnwidth]{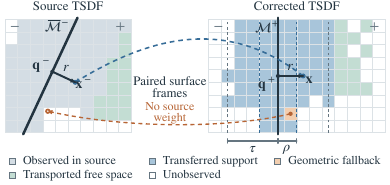}
  \caption{Stage~4: transferred, fallback, and free-space support.}
  \label{fig:mech_recon}
\end{figure}

For $\mathbf{x}\in\mathbb R^3$, $\widetilde{\mathbf x}=[\mathbf{x}^\top,1]^\top$ denotes homogeneous
coordinates, and $[\cdot]_{1:3}$ keeps the first three entries. $\mathbf{T}^-(t),\mathbf{T}^+(t)\in SE(3)$ map the sensor frame at time $t$ to the
world frame before and after the correction.
The map built with $\mathbf{T}^-$ is a volumetric TSDF, here from Voxblox~\cite{Oleynikova_2017}: a regular
grid of voxel size $s$, allocated sparsely in blocks. Each voxel centre $\mathbf{x}$
stores a truncated signed distance $\Phi^-(\mathbf{x})\in[-\tau,\tau]$, positive on the
sensor side, and an integration weight $w^-(\mathbf{x})\ge0$, zero if unallocated. A
voxel is \emph{supported} if its weight is positive; the supported voxels
form the observed support $\Omega^-$.
At a correction, the Marching-Cubes surface~\cite{10.1145/37402.37422} that
the mapper maintains during fusion becomes the source surface
$\mathcal M^-=(V^-,F)$: vertex positions $V^-=\{\mathbf{v}_j^-\}$, triangle indices
$F$, and area-weighted vertex normals $\mathbf{n}_j^-$.
WarpVox stores one timestamped range image per keyframe (KF) in its sensor
frame, $\mathcal C_{\rm KF}=\{(t_i,D_i)\}$: the depth image of each SLAM
keyframe (RGB-D) or the spherical range image of each keyframe scan (LiDAR).
Fig.~\ref{fig:pipeline} summarizes the four stages,
Table~\ref{tab:params} lists all parameters, and
Figs.~\ref{fig:mech_assoc} -- \ref{fig:mech_recon} illustrate association,
clustering, and reconstructed support.

\subsection{Stage 1: Correspondence Establishment}
\label{sec:stage1}

Stage~1 re-associates source vertices with geometrically compatible keyframe
measurements under
the pre-correction poses $\mathbf{T}^-$. For each queried vertex $\mathbf{v}_j^-$, a
$k$-d tree (RGB-D) or grid (LiDAR) over the sensor centres retrieves
candidate keyframes within the index radius. For candidate $r$, with
timestamp $t_r$ and range image $D_r$, the vertex is mapped into its sensor
frame and sampled:
\begin{equation}
\hat{\mathbf v}_{rj}^-=\bigl[[\mathbf{T}^-(t_r)]^{-1}\widetilde{\mathbf v}_j^-\bigr]_{1:3}\ \ \text{and}\ \ 
\mathbf{m}_{rj}=\mathcal S_m\bigl(D_r,\Pi_m(\hat{\mathbf v}_{rj}^-)\bigr).
\label{eq:sensor_sample}
\end{equation}
For modality $m$, $\Pi_m$ is the pinhole (RGB-D) or spherical (LiDAR)
projection, and $\mathcal S_m$ returns one sensor-frame point
$\mathbf{m}_{rj}\in\mathbb R^3$, or none: the depth bilinearly interpolated from at
least two valid pixels and back-projected \mbox{(RGB-D)}, or the
return closest to $\hat{\mathbf v}_{rj}^-$ in a $3{\times}3$ window (LiDAR).

Let $z_{rj}^-$ and $z_{rj}^m$ be the depth (RGB-D) or range (LiDAR) of
$\hat{\mathbf v}_{rj}^-$ and $\mathbf{m}_{rj}$, $\delta_{rj}=\|\mathbf{m}_{rj}-\hat{\mathbf v}_{rj}^-\|$, and
$\phi_{rj}$ the angle between $\mathbf{n}_j^-$ and the viewing ray. A sample must
pass the gate $\delta_{rj}\le g_0+g_1z_{rj}^-$, which for LiDAR also bounds
$|z_{rj}^m-z_{rj}^-|$, and receives the reliability
\begin{equation}
\alpha_{rj}=\frac{|\cos\phi_{rj}|}{1+z_{rj}^-/z_0}\,
e^{-\delta_{rj}/\sigma_g}\,e^{-|z_{rj}^m-z_{rj}^-|/\sigma_z},
\label{eq:alpha}
\end{equation}
with range scale $z_0$ and discrepancy scales $\sigma_g,\sigma_z$; the last
factor applies to RGB-D only. A candidate is retained if its sample passes
the gate and, for RGB-D, $\alpha_{rj}\ge\alpha_{\min}$. Each vertex keeps the
at most $n_{\max}$ retained candidates of largest $\alpha_{rj}$ (LiDAR: of the first 30 retained) as its
\emph{observations} $(t_r,\mathbf{m}_{rj},\alpha_{rj})\in\mathcal O_j$. A vertex with
$\mathcal O_j\neq\emptyset$ is \emph{observed}; unobserved vertices only follow
the Stage-3 deformation.

\subsection{Stage 2: Corrected Surface Targets}
\label{sec:stage2}

The matched measurements keep their sensor-frame coordinates when the
trajectory changes. Stage~2 places them with the corrected keyframe pose
$\widehat{\mathbf T}_r^+$, retrieved by timestamp $t_r$ (RGB-D, interpolated if
needed) or scan index (LiDAR), giving the \emph{corrected sample}
\begin{equation}
\mathbf{q}_{rj}^+=\bigl[\widehat{\mathbf T}_r^+\widetilde{\mathbf m}_{rj}\bigr]_{1:3}.
\label{eq:corrected_target}
\end{equation}
Let $\mathcal J_j$ index the observations of $\mathbf{v}_j^-$ whose pose exists; a
vertex with $\mathcal J_j=\emptyset$ is treated as unobserved. Each sample is
weighted by its reliability, damped with scale $\zeta_m$ by depth (RGB-D),
$\omega_{rj}=\alpha_{rj}/(1+z_{rj}^m/\zeta_m)$, or by displacement (LiDAR),
$\omega_{rj}=\alpha_{rj}/(1+\|\mathbf{q}_{rj}^+-\mathbf{v}_j^-\|/\zeta_m)$. Samples farther than
$\theta_j=\max(\epsilon_m,\kappa\operatorname{median}_{r\in\mathcal J_j}\|\mathbf{q}_{rj}^+-\bar{\mathbf q}_j\|)$
from their $\omega$-weighted mean $\bar{\mathbf q}_j$ are dropped, leaving $I_j$;
$\epsilon_m$ is a floor at the modality's sampling resolution,
$\kappa>1$ keeps $I_j$ nonempty, and with fewer than three samples none is
dropped. The observation-derived target is
\begin{equation}
\mathbf{v}_j^*=\frac{\sum_{r\in I_j}\omega_{rj}\mathbf{q}_{rj}^+}{\sum_{r\in I_j}\omega_{rj}},
\label{eq:target}
\end{equation}
and each observed vertex becomes a \emph{measured control} with displacement $\mathbf{d}_j=\mathbf{v}_j^*-\mathbf{v}_j^-$.

\subsection{Stage 3: Surface Deformation}
\label{sec:stage3}

Stage~3 propagates the targets over the surface by as-rigid-as-possible
(ARAP) deformation~\cite{ARAP_modeling:2007}, which penalizes local shape
distortion while fixing \emph{controls} at prescribed positions; observed
vertices give \emph{measured controls}. Large meshes are solved on a
component-aware proxy whose motion is transferred back, so the source and
warped meshes share their triangles. Connected components follow mesh edges
and are relabelled at each correction; \emph{fragments} have fewer than
$N_{\rm f}$ faces. Algorithm~\ref{alg:stage3} orders the solve (e) and its
control cleanup (a, b), proxy (c, d), and transfer and repair (f).

\begin{algorithm}[t]
\caption{Stage~3 of one correction}
\label{alg:stage3}
\footnotesize
\begin{algorithmic}[1]
\Require source mesh $(V^-,F)$; controls with displacements $\mathbf{d}_j$
\Ensure paired surfaces $\bar{\mathcal M}^-,\mathcal M^+$
\State label components; remove degenerate faces and control-free fragments
\State (a) remove outlier controls once
\State (b) omit fragments without controls; add synthetic controls
\If{$|V^-|>1.3\times P_{\max}$}
  \State (c) build proxy $\mathcal P^-$; (d) proxy targets, Eq.~\eqref{eq:welsch}
  \State (e) solve Eq.~\eqref{eq:arap} on $\mathcal P^-$; (f) transfer to source
\Else
  \State (e) solve Eq.~\eqref{eq:arap} on the source mesh
\EndIf
\For{at most $n_{\rm rep}$ passes} \Comment{(f)}
  \State relax invalid faces; stop if none or no progress
\EndFor
\State remove faces violating $\tau_{\rm e}$ or $\tau_{\rm A}$ and omitted components
\end{algorithmic}
\end{algorithm}

\textit{(a) Outlier controls.}
The prediction $\hat{\mathbf d}_j$ averages the displacements of the $k$ nearest other
controls with weights $\|\mathbf{v}_j^--\mathbf{v}_i^-\|^{-2}$, using only same-component
neighbours when at least $n_{\min}$ exist, so that nearby surface copies
caused by drift keep separate motions. With $e_j=\|\mathbf{d}_j-\hat{\mathbf d}_j\|$,
$\mu=\operatorname{median}_je_j$, and the median absolute deviation
$\mathrm{MAD}=\operatorname{median}_j|e_j-\mu|$, where $1.4826$ is the reciprocal of the standard-normal MAD~\cite{rousseeuw1993mad},
control $j$ is an \emph{outlier} if
$e_j>\mu+\gamma\max(1.4826\,\mathrm{MAD},\sigma_{\min})$.

\textit{(b) Components without controls.}
A fragment that lost all its controls is \emph{omitted}; every other
component without a control receives three \emph{synthetic controls} at
mutually distant vertices, with the coordinate-wise median displacement of
the $k$ controls nearest to its centroid.

\textit{(c) Proxy.}
A mesh with more than $1.3\times P_{\max}$ vertices is deformed through a proxy
$\mathcal P^-=(P^-,F_P)$ built by vertex
clustering~\cite{rossignac1993vertexclustering}: each (cell, component) pair
of cubic cells with side $h=(A_{\mathcal M}/P_{\max})^{1/2}$, $A_{\mathcal M}$
the mesh area, becomes one proxy vertex $\mathbf{p}_a^-$, placed with the quadric
error metric (QEM)~\cite{garland1997qem}; $\pi(j)$ is the proxy vertex of
$\mathbf{v}_j^-$.

\textit{(d) Proxy targets.}
Vertex $a$ starts from
$\mathbf{p}_a^{(0)}=\mathbf{p}_a^-+|\mathcal K_a|^{-1}\sum_{j\in\mathcal K_a}\mathbf{d}_j$, the mean
displacement of its controls $\mathcal K_a=\{j\in\mathcal C:\pi(j)=a\}$
among the surviving measured and synthetic controls $\mathcal C$, and is
\emph{controlled} if $\mathcal K_a\neq\emptyset$; a proxy component split off without
one has three vertices controlled at $\mathbf{p}_a^{(0)}=\mathbf{p}_a^-$. $\mathcal M_P$ holds
the controlled vertices with a measured control; the others have
\emph{synthetic} targets. A local rigid fit $(\hat{\mathbf R}_a,\hat{\mathbf t}_a)$ to the pairs
$(\mathbf{p}_b^-,\mathbf{p}_b^{(0)})$ of the $k$ nearest $b\in\mathcal M_P\setminus\{a\}$, by
Procrustes alignment~\cite{schoenemann1966procrustes} that favours near
neighbours preserving their mutual distances and is reweighted with the
Welsch weights $\nu(r)=e^{-r^2/2\sigma_a^2}$~\cite{yao2020welsch} of its
residuals $r_b$ at robust scale
$\sigma_a=\operatorname{median}_br_b+1.4826\,\mathrm{MAD}_b(r_b)$ per round,
floored at $10^{-6}\max(1\,\mathrm{m},\eta_a)$ for $k$-th-neighbour distance $\eta_a$,
predicts
$\hat{\mathbf p}_a=\hat{\mathbf R}_a\mathbf{p}_a^-+\hat{\mathbf t}_a$. A measured target is \emph{gross} if
$r_a=\|\mathbf{p}_a^{(0)}-\hat{\mathbf p}_a\|\ge c_{\rm g}\sigma_a$, and $2G_K>N_K$ denotes a
strict majority of gross targets among the $N_K$ fitted measured targets of
component $K$. The constrained target is
\begin{equation}
\mathbf{p}_a^*=\begin{cases}
\hat{\mathbf p}_a, & a\ \text{gross},\ 2G_K>N_K,\\
\hat{\mathbf p}_a+\nu(r_a)(\mathbf{p}_a^{(0)}-\hat{\mathbf p}_a), & a\notin\mathcal M_P,\\
\mathbf{p}_a^{(0)}, & \text{otherwise},
\end{cases}
\label{eq:welsch}
\end{equation}
and a vertex with too few neighbours for a fit keeps $\mathbf{p}_a^{(0)}$.

\textit{(e) ARAP.}
The deformed proxy positions $P^+=\{\mathbf{p}_a^+\}$ are fixed to $\mathbf{p}_a^*$ at
controlled vertices $\mathcal C_P$ and optimized elsewhere, with one rotation
$\mathbf{R}_a\in SO(3)$ per vertex:
\begin{equation}
\min_{P^+,\{\mathbf{R}_a\}}\sum_{a}\sum_{\substack{f\in\operatorname{star}_P(a)\\(b,c)\in f}}\!\tfrac{c^f_{bc}}{3}
\|(\mathbf{p}_b^+-\mathbf{p}_c^+)-\mathbf{R}_a(\mathbf{p}_b^--\mathbf{p}_c^-)\|^2,
\label{eq:arap}
\end{equation}
where $\operatorname{star}_P(a)$ is the one-ring of proxy triangles incident
to $a$, $(b,c)$ runs over their edges, and
$c^f_{bc}=\tfrac12\cot\vartheta^f_{bc}$ uses the angle opposite $(b,c)$ in
rest triangle $f$; summing over incident faces gives the symmetric
cotangent weight $c_{bc}=\sum_{f\supset(b,c)}c^f_{bc}$~\cite{10.1007/978-3-662-05105-4_2}.
Libigl~\cite{libigl} runs 20 local -- global steps.

\textit{(f) Transfer and repair.}
Each source vertex takes the proxy motion \emph{topology-locally}, from the
rest triangle $f_j$ of $\operatorname{star}_P(\pi(j))$ closest to $\mathbf{v}_j^-$:
$\mathbf{v}_j^+=\mathbf{v}_j^-+\sum_{b\in f_j}\lambda_{jb}(\mathbf{p}_b^+-\mathbf{p}_b^-)$, with $\lambda_{jb}$
the barycentric coordinates of the closest point, so the transfer stays
within its component. Repair flags a face as \emph{invalid} if its edge
stretch $\xi^{\rm e}=\max_e\ell^+_e/\ell^-_e\ge\tau_{\rm e}$, area growth
$\xi^{\rm A}=A^+/A^-\ge\tau_{\rm A}$, or aspect ratio
$\xi^{\rm asp}=(\ell^+_{\max})^2/(2A^+)\ge\tau_{\rm asp}$ with
$\ell^+_{\max}\ge\ell_{\min}$, for source and warped edge lengths $\ell^\pm$
and areas $A^\pm$; Jacobi relaxation moves the displacement of each of its
vertices halfway to its edge neighbours' mean, others fixed, until
the largest update falls below $10^{-5}$\,m. The retained triangles $\bar F\subseteq F$
define the paired surfaces $\bar{\mathcal M}^-=(\bar V^-,\bar F)$ and
$\mathcal M^+=(\bar V^+,\bar F)$.

\begin{table}[t]
\centering
\caption{WarpVox parameters, one setting per modality for all datasets ($s$: voxel size).}
\label{tab:params}
\scriptsize
\setlength{\tabcolsep}{2.5pt}
\resizebox{\columnwidth}{!}{%
\begin{tabular}{@{}lll@{}}
\toprule
Quantity & RGB-D & LiDAR \\
\midrule
\multicolumn{3}{@{}l}{\textit{Stage~1 (Sec.~\ref{sec:stage1})}}\\
KF; range image $D_i$ & SLAM KF; depth image & scan; $64{\times}2048$ image \\
Queried vertices; index radius & all; far frustum corner at max.\ range & 1 per 0.5\,m cell; 25\,m \\
Valid range & 0.1 -- 5\,m & 0.5 -- 25\,m \\
Gate $g_0+g_1z^-_{rj}$ & $0.08+0.01z^-_{rj}$\,m & $0.25+0.003z^-_{rj}$\,m \\
$\sigma_g{=}0.6g_0$ / $\sigma_z$ / $z_0$, Eq.~\eqref{eq:alpha} & 0.048 / 0.08 / 8\,m & 0.15 / -- / 40\,m \\
$\alpha_{\min}$ / $n_{\max}$ & 0.05 / 15 & -- / 15 of first 30 \\
\multicolumn{3}{@{}l}{\textit{Stage~2 (Sec.~\ref{sec:stage2})}}\\
Pose $\widehat{\mathbf T}_r^+$ & interp.\ (gap $\le3\times$ median) & scan pose \\
$\zeta_m$ / $\epsilon_m$ / $\kappa$ & 3\,m / 0.02\,m / 2.5 & 20\,m / 0.05\,m / 2.5 \\
\multicolumn{3}{@{}l}{\textit{Stage~3 (Sec.~\ref{sec:stage3}, Alg.~\ref{alg:stage3}), both}}\\
$N_{\rm f}$ / $k$ / $n_{\min}$ / $\gamma$ / $\sigma_{\min}$ & \multicolumn{2}{l}{100 faces / 20 / 16 / 1.5 / 0.05\,m} \\
$P_{\max}$ / ARAP iterations & \multicolumn{2}{l}{60{,}000, proxy if $|V^-|>1.3\times P_{\max}$ / 20} \\
Welsch rounds / $c_{\rm g}$ / min.\ nbrs. & \multicolumn{2}{l}{4 / 4.685 / $\ge6$} \\
$\tau_{\rm e}$ / $\tau_{\rm A}$ / $\tau_{\rm asp}$ / $\ell_{\min}$ & \multicolumn{2}{l}{3 / 6 / 20 / 0.5\,m} \\
$n_{\rm rep}$ / Jacobi steps per pass & \multicolumn{2}{l}{3 / 80 (both at most)} \\
\multicolumn{3}{@{}l}{\textit{Stage~4 (Sec.~\ref{sec:stage4}), both}}\\
$\tau$ / $\rho$ / $w_{\max}$ / transport cell & \multicolumn{2}{l}{$4s$ / $1.5s$ / $10^4$ / $\tau$} \\
\bottomrule
\end{tabular}}
\end{table}

\subsection{Stage 4: Source-Supported TSDF Reconstruction}
\label{sec:stage4}

Stage~4 restores the TSDF at the source resolution by a pullback: each
voxel near $\mathcal M^+$ takes its distance from $\mathcal M^+$, and its
support, weight, and sign from the source TSDF at its preimage; fallback
covers the unsupported voxels near $\mathcal M^+$, and transport carries the
rest of the observed volume.

\emph{Surface-local reconstruction} covers voxel centres $\mathbf{x}$ within
$\tau$ of $\mathcal M^+$ in blocks with a warped vertex and their 26
neighbours. A closest-triangle query~\cite{10.1145/2601097.2601199} returns face $f=(a,b,c)$, closest point $\mathbf{q}^+$, and barycentric
coordinates $\boldsymbol\beta$, and $\mathbf{q}^-=\sum_{k\in f}\beta_k\bar{\mathbf v}_k^-$ on $\bar{\mathcal M}^-$. With unit normals $\mathbf{n}_f^\pm$ of $f$ on $\bar{\mathcal M}^-$ and
$\mathcal M^+$, oriented by the vertex order of $F$, and unit directions
$\mathbf{t}_f^\pm$ of edge $(a,b)$, frames
$\mathbf{R}_f^\pm=[\mathbf{t}_f^\pm,\,\mathbf{n}_f^\pm\times \mathbf{t}_f^\pm,\,\mathbf{n}_f^\pm]\in SO(3)$ define the
local-rigid pullback
\begin{equation}
\Psi_f(\mathbf{x})=\mathbf{q}^-+\mathbf{R}_f^-(\mathbf{R}_f^+)^\top(\mathbf{x}-\mathbf{q}^+),
\label{eq:inverse_map}
\end{equation}
which maps the surface-relative offset into the source triangle's
frame~\cite{sumner2004deformationtransfer}; let $\mathbf{x}^-=\Psi_f(\mathbf{x})$,
$r(\mathbf{x})=\|\mathbf{x}-\mathbf{q}^+\|$, and $d^+(\mathbf{x})=\min(\tau,r(\mathbf{x}))$. A trilinear source sample at
$\mathbf{x}^-$ is \emph{valid} if every source voxel with a nonzero coefficient is
supported, and \emph{sign-consistent} if their distances share one
nonzero sign. The transferred weight, capped at $w_{\max}$, is
\begin{equation}
w_{\rm src}^+(\mathbf{x})=\begin{cases}
\bar w^-(\mathbf{x}^-), & \text{valid sample at } \mathbf{x}^-,\\
w^-(\mathbf{y}_0(\mathbf{x}^-)), & \text{otherwise},
\end{cases}
\label{eq:source_weight}
\end{equation}
with interpolated weight $\bar w^-$ and containing voxel $\mathbf{y}_0(\mathbf{x}^-)$;
$\mathbf{x}$ is \emph{source-supported} if $w_{\rm src}^+(\mathbf{x})>0$. With geometric sign
$s_f^+(\mathbf{x})=\operatorname{sgn}((\mathbf{x}-\mathbf{q}^+)^\top \mathbf{n}_f^+)$, the source TSDF sets the
sign
\begin{equation}
s_{\rm tr}(\mathbf{x})=\begin{cases}
s_f^+(\mathbf{x})\operatorname{sgn}(g_f), & g_f\ \text{available},\\
\operatorname{sgn}\bar\Phi^-(\mathbf{x}^-), & \text{else, if sign-consistent},\\
s_f^+(\mathbf{x}), & \text{otherwise},
\end{cases}
\label{eq:sign}
\end{equation}
where $\bar\Phi^-$ is the interpolated source distance, and
$g_f=[\bar\Phi^-(\mathbf{q}^-+s\,\mathbf{n}_f^-)-\bar\Phi^-(\mathbf{q}^--s\,\mathbf{n}_f^-)]/(2s)$, its central
difference across the paired source face, calibrates the normal toward free
space, available if both samples are valid and $g_f\neq0$.
\emph{Transferred} voxels are source-supported: narrow set
$\mathcal N_{\rm tr}$ with $r(\mathbf{x})\le\rho$, and extended set $\mathcal E$
with $\rho<r(\mathbf{x})\le\tau$, keeping a voxel with a valid sample only if
$g_f$ is available.

\emph{Fallback} supplies a surface prior where the pullback has no source
support, $w_{\rm src}^+(\mathbf{x})=0$ and $r(\mathbf{x})\le\rho$, with weight
$w_{\rm fb}(\mathbf{x})=\operatorname{clamp}_{[0,1]}((\rho-r(\mathbf{x}))/s)$, withheld where
$\mathbf{q}^+$ lies on a boundary edge (incident to one face) or its endpoint; the
voxels with $w_{\rm fb}(\mathbf{x})>0$ form $\Omega_{\rm fb}$. After removing the
voxels of $\mathcal E$ that would add a zero crossing or are disconnected from
$\mathcal N_{\rm tr}\cup\Omega_{\rm fb}$, $\mathcal N_{\rm tr}$ and the rest of
$\mathcal E$ form $\Omega_{\rm tr}$.

\emph{Observed-volume transport} carries the source state through the same
paired frames. Observed source voxels $\mathbf{y}\in\Omega^-$ are grouped into
truncation-sized cells; each cell $c$ uses the source face closest to its
observed-voxel centroid and its warped copy, unless either is degenerate, to
define $\Gamma_c(\mathbf{y})=\mathbf{q}_c^++\mathbf{R}_c^+(\mathbf{R}_c^-)^\top(\mathbf{y}-\mathbf{q}_c^-)$,
and the output voxels it covers are sampled at $\Gamma_c^{-1}(\mathbf{x})$. Samples that reach one
output voxel from connected equal or 26-neighbouring source voxels form one
sheet, which contributes the distance and weight of its most interior ($L_\infty$) sample;
distinct sheets are fused by weighted mean distance and summed
weight. On the reconstructed band, the sheet touching the source voxel of the
pullback of $\mathbf{x}$ is already represented, and the others add their weight
$w_{\rm add}^+(\mathbf{x})$.
Elsewhere, sheets fill empty voxels: fills of opposite sign to a reconstructed
26-neighbour are dropped, and a minimum $s$--$t$ cut keeps the
maximum-weight fills without opposite-sign neighbours, so no zero crossing is
added, forming $\Omega_{\rm vol}$ with $\Phi_{\rm vol}^+$ and $w_{\rm vol}^+$.
In the cut graph, the vertices are the fills with an opposite-sign fill in their
26-neighbourhood, the terminal edges $s\to u$ and $v\to t$ have capacities
$w(u)$ and $w(v)$ for non-negative fills $u$ and negative fills $v$, and the
edge $u\to v$ of each such pair has infinite capacity; the remaining fills enter
Eq.~\eqref{eq:hybrid_tsdf} as $\Omega_{\rm vol}$.\looseness=-1

The three sets are disjoint, and
$\Omega^+=\Omega_{\rm tr}\cup\Omega_{\rm fb}\cup\Omega_{\rm vol}$ is the set of
supported output voxels:
\begin{equation}
(\Phi^+,\widetilde w^+)=\begin{cases}
(s_{\rm tr}d^+,\,w_{\rm src}^++w_{\rm add}^+), & \mathbf{x}\in\Omega_{\rm tr},\\
(s_f^+d^+,\,w_{\rm fb}+w_{\rm add}^+), & \mathbf{x}\in\Omega_{\rm fb},\\
(\Phi_{\rm vol}^+,\,w_{\rm vol}^+), & \mathbf{x}\in\Omega_{\rm vol},
\end{cases}
\label{eq:hybrid_tsdf}
\end{equation}
with $w^+=\min(w_{\max},\widetilde w^+)$. The resulting native TSDF
replaces the active map, and fusion continues on it.

\subsection{Complexity}
\label{sec:complexity}

Let $V_q$ be the number of queried vertices, $Q$ that of examined
vertex -- keyframe pairs, $K_{\rm KF}$ that of stored keyframes with $|D|$
samples each, $A$ that of Marching-Cubes cells that emit triangles of
$\mathcal M^-$, $P$ that of vertices in the deformation solve (the proxy size,
or $|V^-|$ on the direct path), and $X^-,X^+$ the source and output voxel
slots. A correction costs
$C_{\rm corr}=C_{\rm assoc}+C_{\rm def}(A,P)+C_{\rm vol}(X^-,X^+)$ over
Stages~1 -- 2, 3, and 4. Reading every keyframe, rebuilding and querying the index, and testing the
examined pairs give
$C_{\rm assoc}=O(K_{\rm KF}|D|+(K_{\rm KF}+V_q)\log K_{\rm KF}+Q)$ for RGB-D
and $O(K_{\rm KF}|D|+V_q+Q)$ for LiDAR, where $Q$ counts only the vertex -- keyframe
pairs the index returns, so $Q\ll K_{\rm KF}V_q$; $C_{\rm def}$ covers proxy
construction, target consolidation, ARAP, transfer, and repair, and
$C_{\rm vol}$ surface-local reconstruction and observed-volume transport.
$C_{\rm def}$ grows with $P$ through the ARAP solve and with $A$ through source mesh processing; for large meshes, the proxy limits $P$. $C_{\rm vol}$ grows with $X^-+X^+$. Under the same $P_{\max}$, KITTI has $10.5\times$ larger meshes and $12.7\times$ more voxel slots than Kimera-Multi at 0.25\,m, while $C_{\rm def}$ is only $1.8\times$ and $C_{\rm vol}$ $8.9\times$ higher (Table~\ref{tab:runtime_breakdown}).
Reintegrating $N$ frames costs $\Theta(N|D|)$.\looseness=-1

\section{Experiments}
\label{sec:experiments}

\subsection{Evaluation Protocol}

\begin{table}[t]
\centering
\caption{\textbf{Mean reconstruction accuracy and core time at
0.25 m.}}
\label{tab:broad_main}
\scriptsize
\setlength{\tabcolsep}{1.7pt}
\resizebox{\columnwidth}{!}{%
\begin{tabular}{llrrrrr}
\toprule
Data & Method & F@10 (\%) $\uparrow$ & F@25 (\%) $\uparrow$ & F@50 (\%) $\uparrow$ & CD (cm) $\downarrow$ & Time (s) $\downarrow$ \\
\midrule
\multirow{6}{*}{Kimera (39)}
 & Uncorrected & 7.00 & 19.29 & 34.91 & 247.7 & -- \\
 & Open3D & 8.13 & 22.94 & 41.30 & 114.9 & -- \\
 & Voxgraph & 8.27 & 22.78 & 39.49 & 142.2 & 5.54 \\
 & Wavemap & 1.73 & 11.54 & 30.91 & 132.1 & 8.32 \\
 & Voxblox reint. & 10.93 & 28.71 & 48.67 & 101.9 & 109.25 \\
 & \textbf{WarpVox} & 11.13 & 28.76 & 48.39 & 103.1 & 2.28 \\
\midrule
\multirow{6}{*}{KITTI (12)}
 & Uncorrected & 7.13 & 27.91 & 49.22 & 126.2 & -- \\
 & Open3D & 13.50 & 38.58 & 61.02 & 82.9 & -- \\
 & Voxgraph & 9.38 & 31.89 & 52.49 & 124.8 & 4.53 \\
 & Wavemap & 5.23 & 33.10 & 62.55 & 71.1 & 2.68 \\
 & Voxblox reint. & 13.21 & 44.29 & 67.45 & 67.3 & 15.73 \\
 & \textbf{WarpVox} & 13.00 & 43.97 & 67.07 & 68.8 & 5.23 \\
\bottomrule
\end{tabular}}
\parbox{\columnwidth}{\vspace{2pt}\scriptsize A dash: no correction (Uncorrected) or not timed (Open3D).}
\end{table}

\noindent\textbf{Data and execution.}
Each bag is processed once end-to-end. ORB-SLAM3 and Voxblox run from the start, and each WarpVox
correction replaces the active volume before fusion resumes. Keyframe range
images are cached online, eliminating bag rewind and preprocessing
at loop events. We
evaluate 39 RGB-D loop closures from 18 Kimera-Multi
sequences~\cite{10342377} and 12 LiDAR cases from
six KITTI sequences~\cite{Geiger2013IJRR}. PGMO, ElasticFusion, repeated
correction, and ablation share ten Kimera-Multi sequences, and the 0.10\,m
evaluation uses 11 of the 39 cases; both subsets were sampled once. The uncompressed 16-bit RGB-D
cache occupies \mbox{0.9 -- 3.6}\,GiB (mean 2.1\,GiB; 1349 -- 5707 keyframes).

\noindent\textbf{Reference and alignment.}
All methods reconstruct the same temporal interval. Kimera-Multi uses the
official ground-truth (GT) point cloud cropped to a 5\,m tube around the GT
trajectory, matching Voxblox's maximum integration range. KITTI uses the
Velodyne cloud aggregated at GT poses within the mapper's 25\,m
ray range. Predictions outside the GT frame are aligned using only
timestamp-matched trajectory positions.
Voxgraph uses its optimized submap-pose trajectory;
reconstructions driven by the corrected ORB-SLAM3~\cite{ORBSLAM3_TRO} trajectory share one
alignment per case.\looseness=-1

\noindent\textbf{Baselines.}
Uncorrected Voxblox uses the pre-correction trajectory.
Open3D~\cite{zhou2018open3dmodernlibrary3d} provides an independent TSDF
rebuild, Wavemap~\cite{reijgwart2023wavemap} a wavelet occupancy rebuild,
and Voxblox reintegration~\cite{Oleynikova_2017} the representation-matched
TSDF reference. These methods re-fuse every range frame using the corrected
trajectory interpolated to each timestamp. Voxgraph~\cite{reijgwart2020voxgraph}
optimizes rigid TSDF submaps in its own frame.

\noindent\textbf{Metrics and timing.}
We report F1-scores F@10/25/50 from bidirectional nearest-neighbour tests at
0.10/0.25/0.50\,m and the Chamfer distance (CD), the mean
nearest-neighbour distance in both directions. All methods share each case's
crop, two-million-point sample, and random seed. Main TSDF experiments use
0.25\,m voxels and 1.0\,m truncation; Wavemap uses a matched 0.25\,m finest
level and is scored on its official occupancy point cloud. Core time is measured in
memory on an AMD Ryzen 7 9700X (64\,GB RAM) and covers integration,
optimization, or the applicable WarpVox stages, excluding I/O and PGMO
MeshFrontend construction.

\subsection{Reconstruction Fidelity and Update Cost}

At 0.25\,m, WarpVox is the closest method to reintegration at every
threshold (Table~\ref{tab:broad_main}).

\begin{table}[!t]
\centering
\caption{\textbf{Mean WarpVox core-time breakdown in seconds.}}
\label{tab:runtime_breakdown}
\scriptsize
\setlength{\tabcolsep}{1.25pt}
\setlength{\aboverulesep}{0pt}\setlength{\belowrulesep}{0pt}\renewcommand{\arraystretch}{1.2}
\begin{tabular}{@{\hspace{3pt}}c@{\hspace{3pt}}|@{\hspace{3pt}}rrrrr@{\hspace{3pt}}|@{\hspace{3pt}}c@{\hspace{3pt}}}
\toprule
Setting & Assoc. & Target & ARAP & Topol. & TSDF & Total $\downarrow$ \\
\midrule
Kimera, 25 cm (39) & 0.199 & 0.399 & 1.419 & 0.008 & 0.253 & 2.278 \\
KITTI, 25 cm (12)   & 0.310 & 0.069 & 2.457 & 0.147 & 2.245 & 5.229 \\
Kimera, 10 cm (11) & 2.623 & 0.244 & 5.298 & 0.004 & 1.257 & 9.426 \\
\bottomrule
\end{tabular}
\vspace{1pt}
\end{table}

\begin{figure*}[!t]
\centering
\setlength{\tabcolsep}{0pt}
\renewcommand{\arraystretch}{0.2}
\newcommand{\qa}[1]{\includegraphics[width=.23\linewidth,trim=150 150 150 150,clip]{#1}}
\newcommand{\qb}[1]{\includegraphics[width=.23\linewidth,trim=250 70 250 70,clip]{#1}}
\newcommand{\qc}[1]{\includegraphics[width=.23\linewidth,trim=200 20 200 20,clip]{#1}}
\newcommand{\qd}[1]{\includegraphics[width=.23\linewidth,trim=100 20 100 20,clip]{#1}}
\begin{tabular}{cccc}
\qb{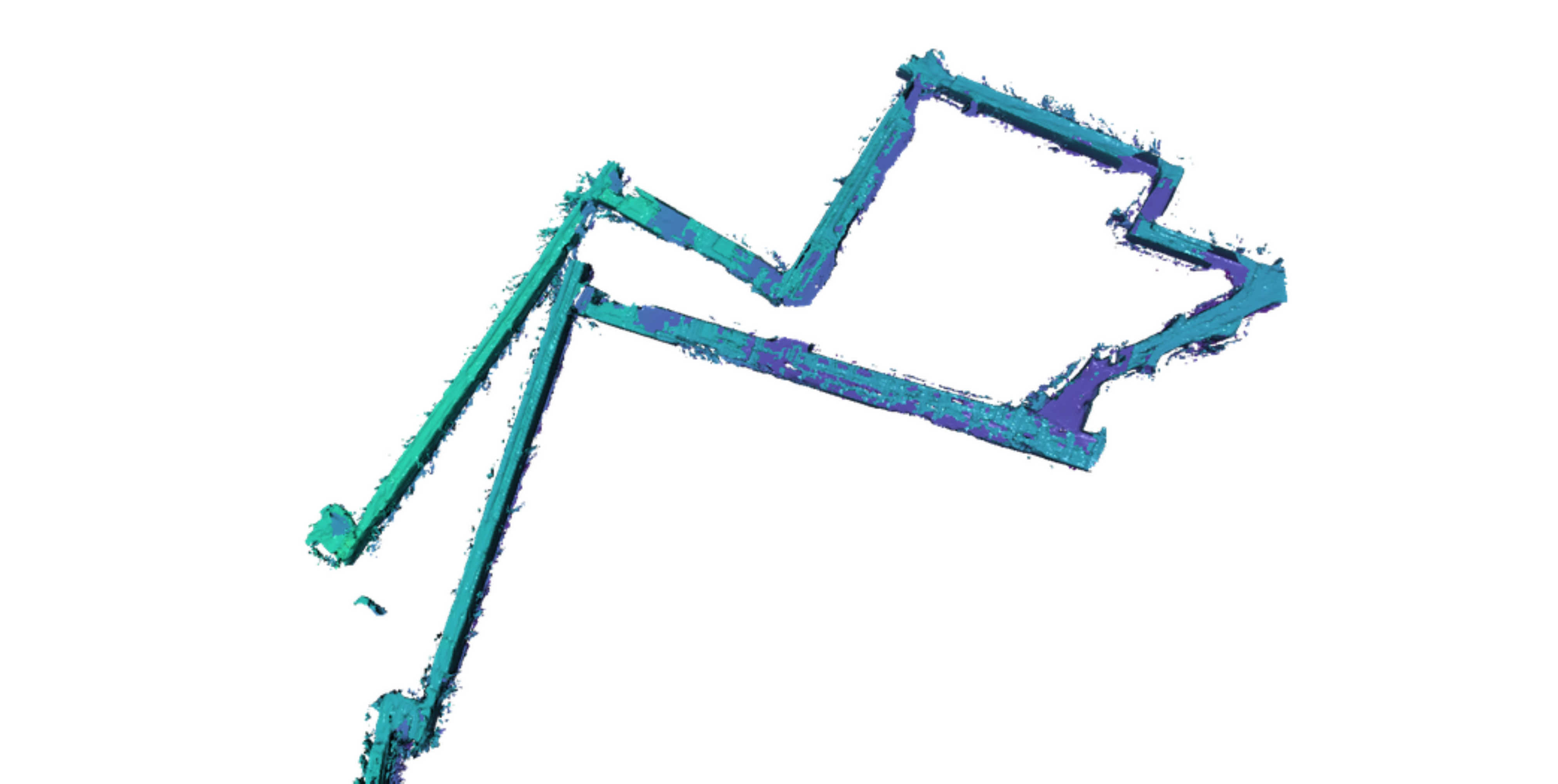} &
\qb{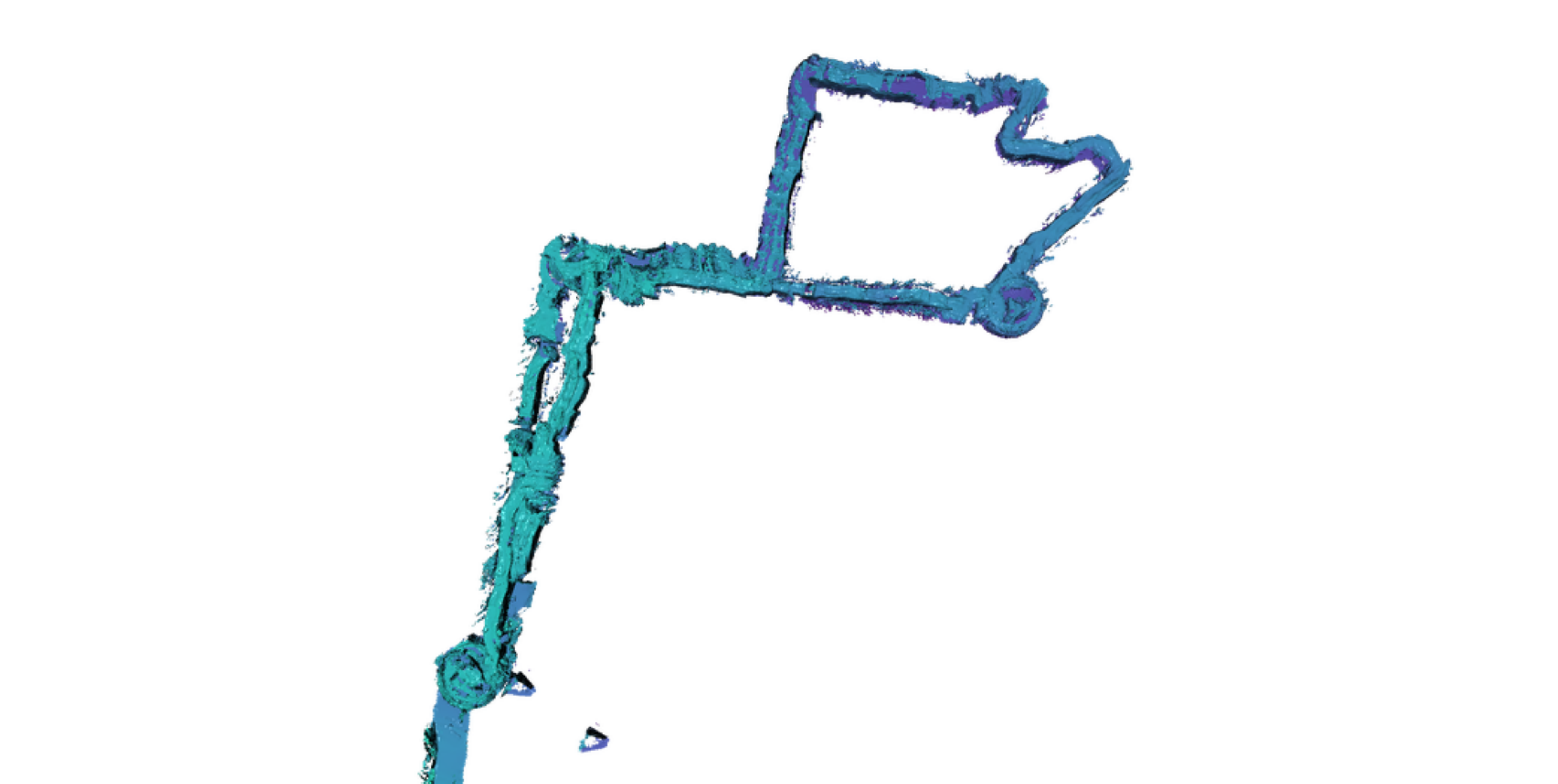} &
\qb{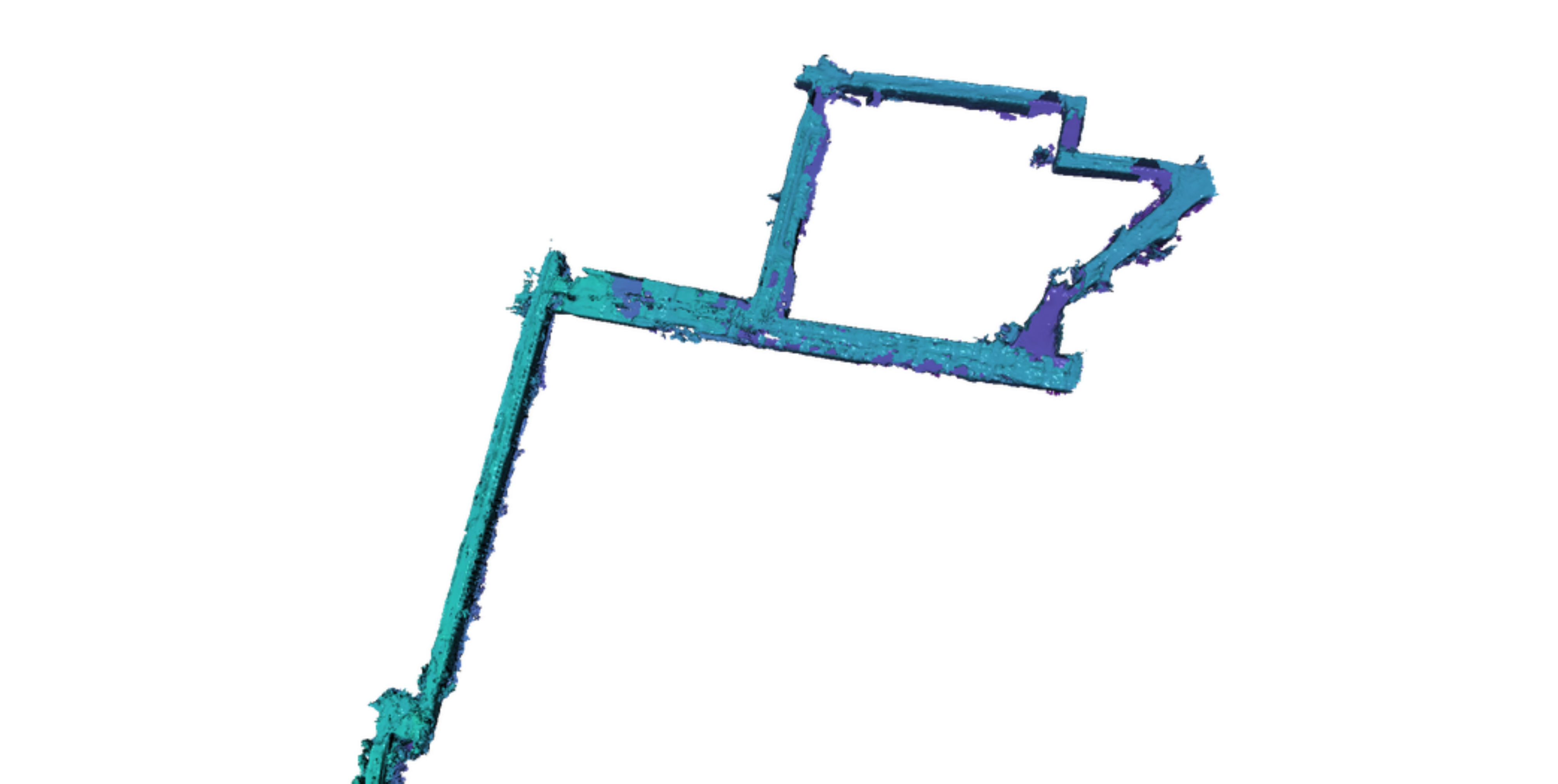} &
\qb{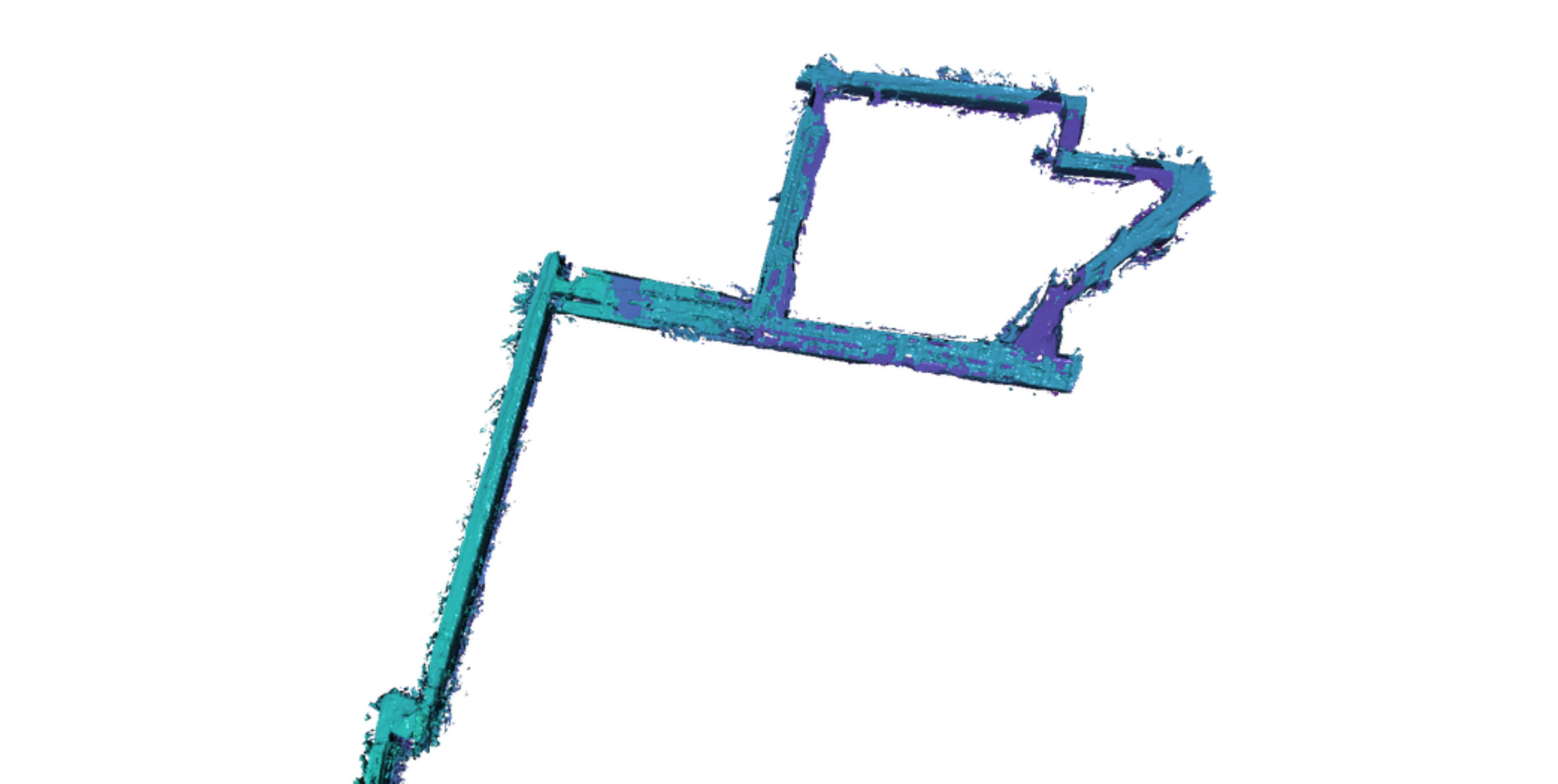} \\[2pt]
\qd{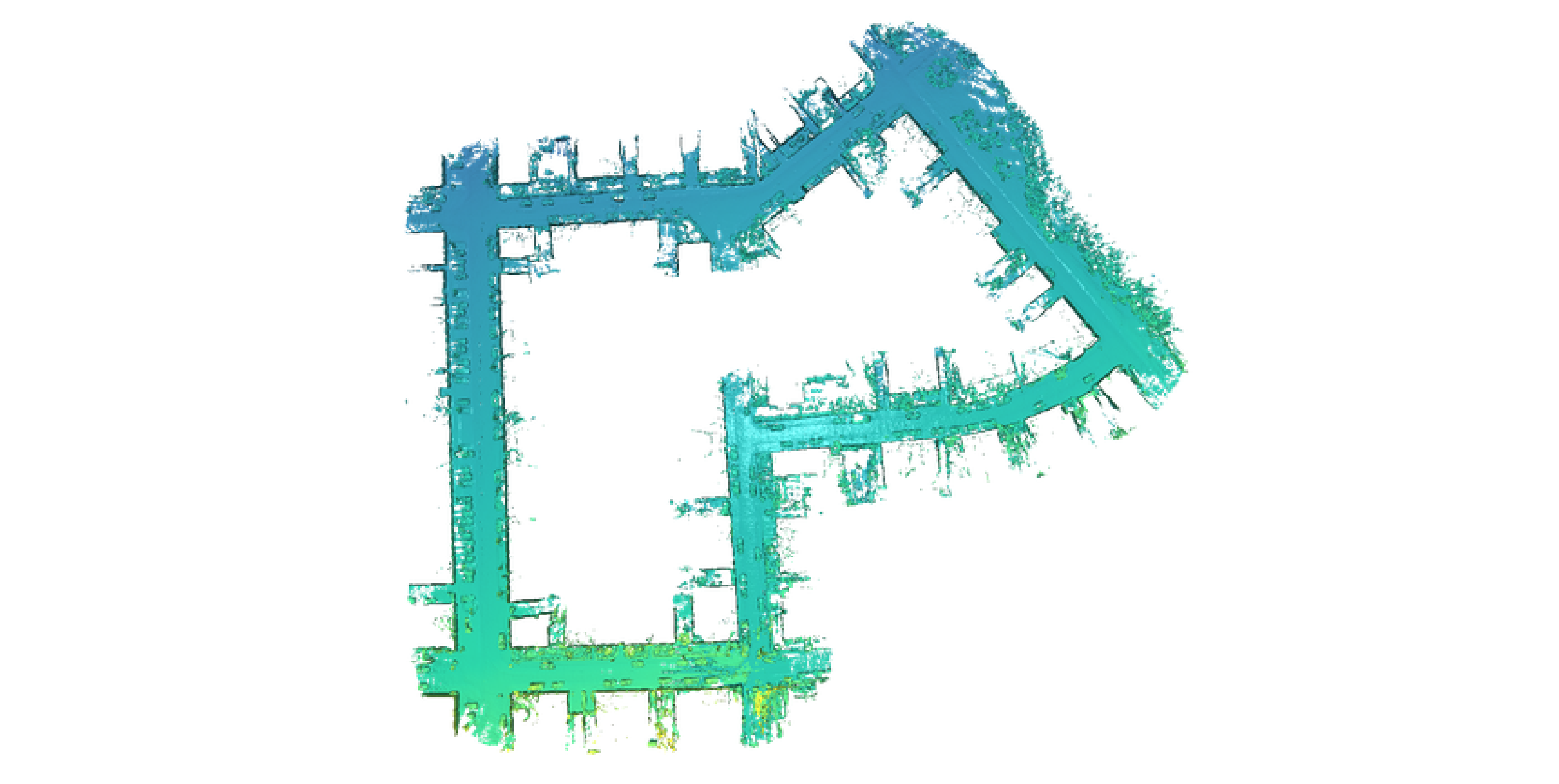} &
\qd{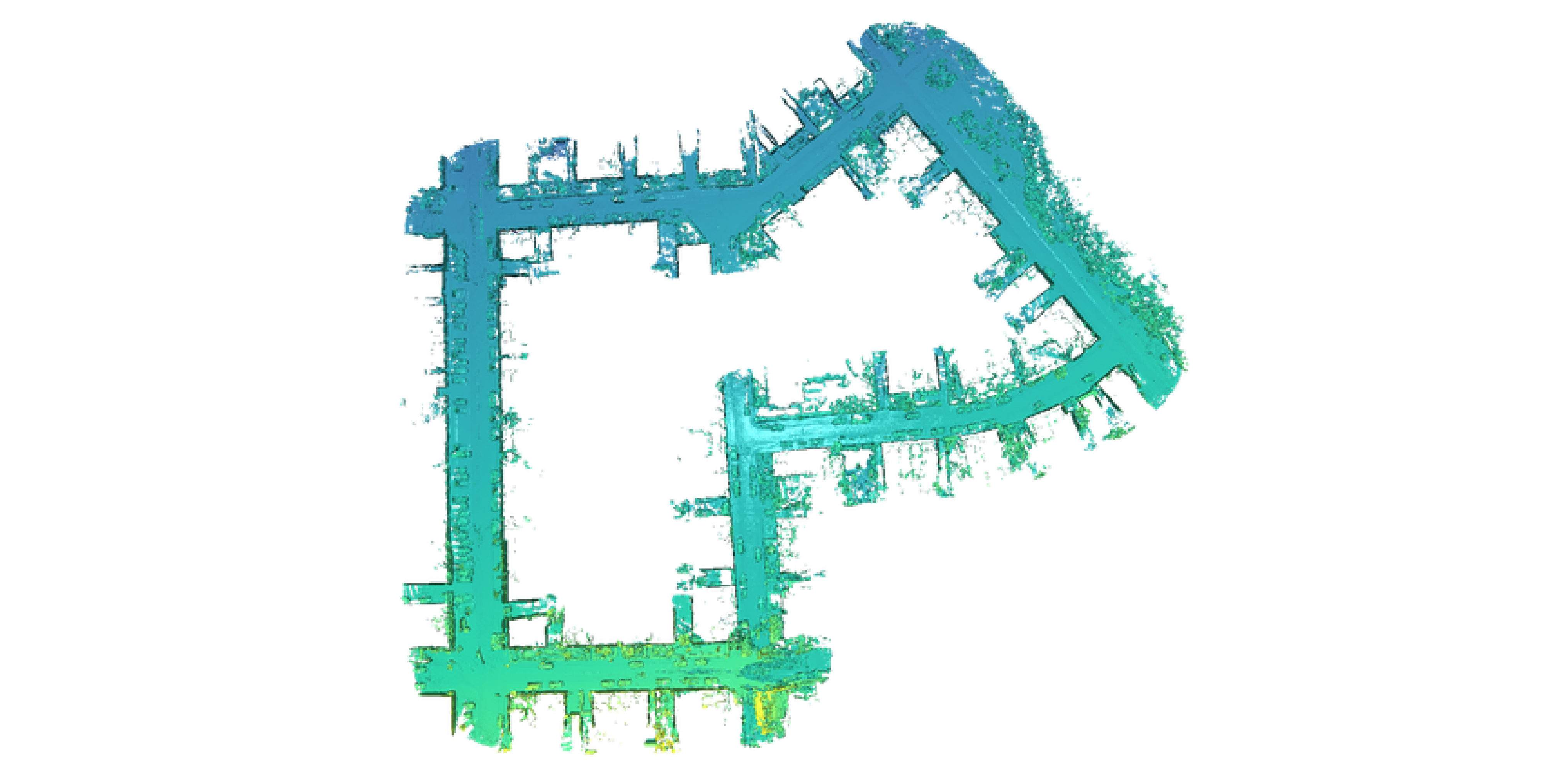} &
\qd{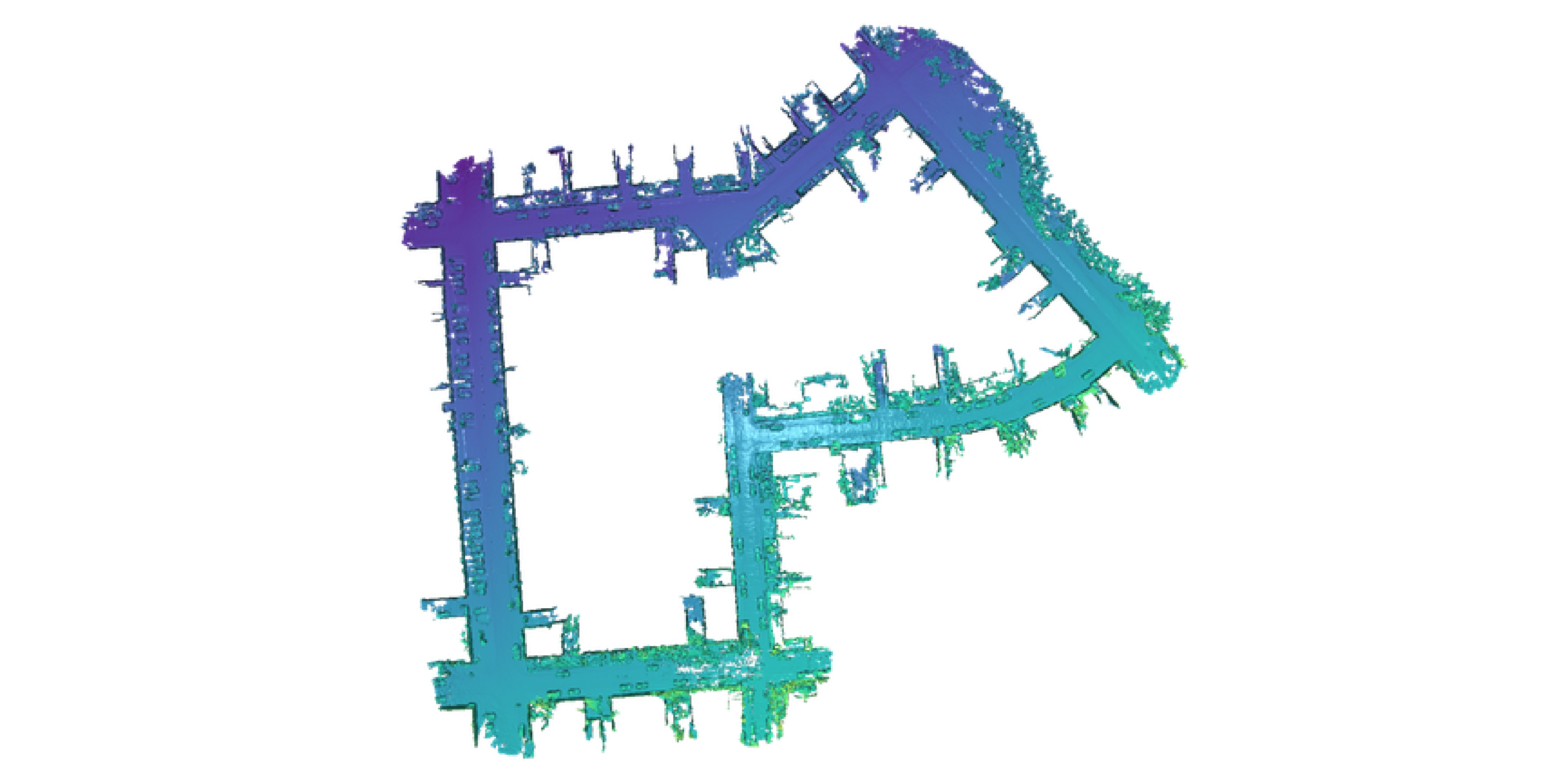} &
\qd{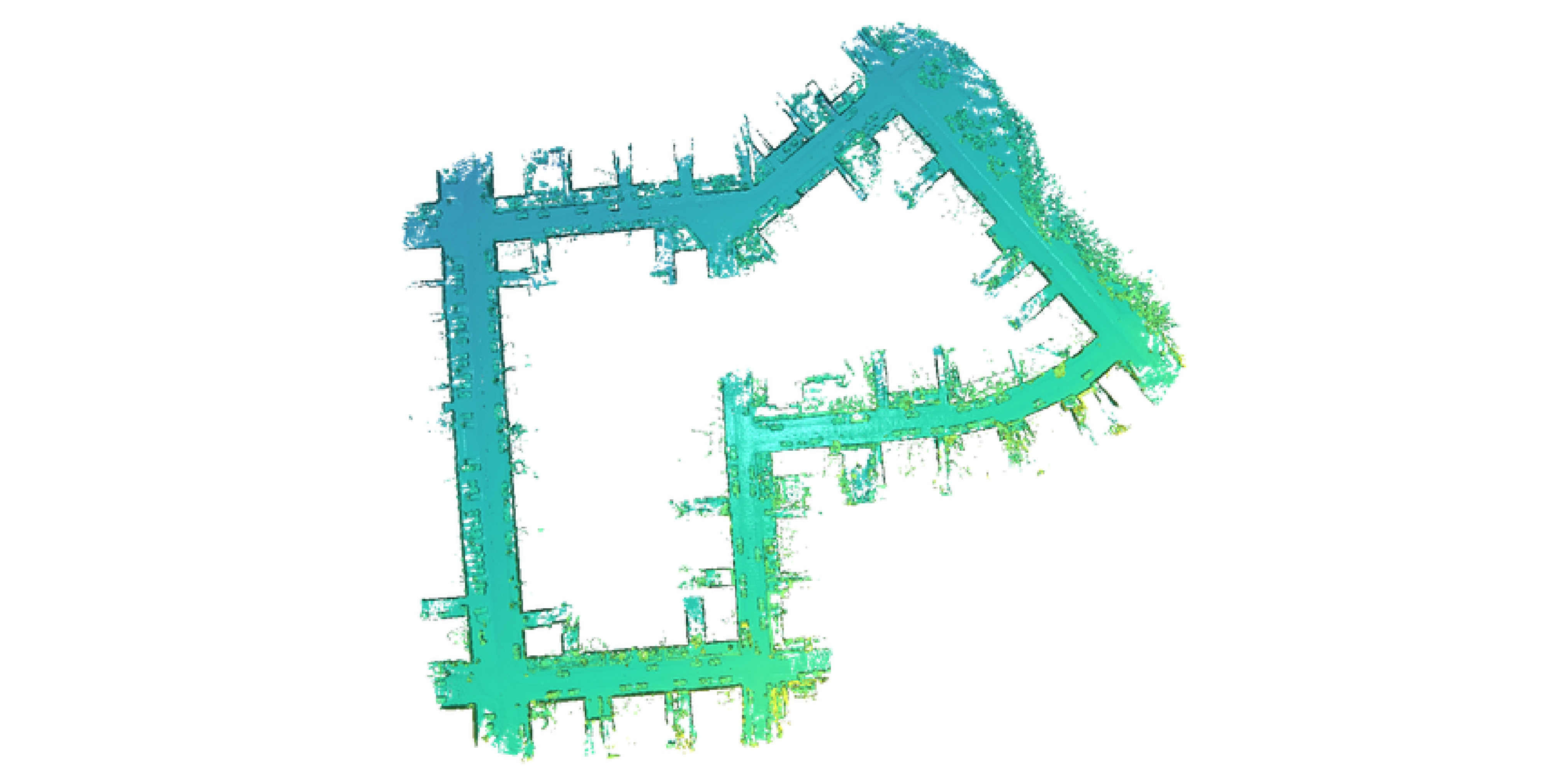} \\[2pt]
\small Voxblox$_{\mathrm{Pre}}$ &
\small Voxgraph &
\small \textbf{WarpVox} &
\small Voxblox reintegration
\end{tabular}
\caption{\textbf{Qualitative reconstruction comparison at 0.25 m.} One
Kimera-Multi loop-closure case (top) and one KITTI case (bottom), each row
in the same view across methods.
Colours encode vertex height.}
\label{fig:qualitative_ral}
\end{figure*}

On Kimera-Multi, WarpVox differs from reintegration by
$+0.20/+0.05/-0.28$\,pp at F@10/F@25/F@50, and on KITTI by $-0.32$\,pp at
F@25 in dataset mean. Its CD stays within 1.5\,cm of reintegration on both
datasets, below every other correction baseline. Per-event F@25 differences fall on both sides of zero, from $-1.91$ to $+2.59$\,pp on Kimera-Multi and from $-2.03$ to
$+1.80$\,pp on KITTI. WarpVox is $47.95\times$ faster
than reintegration on Kimera-Multi and $3.01\times$ on KITTI. The KITTI speedup reflects lower-cost sparse-LiDAR replay and WarpVox's
larger active surface and output volume. Voxgraph improves over uncorrected
Voxblox at every threshold by aligning rigid SDF submaps, but stays $5.98$
and $12.08$\,pp below WarpVox at F@25 on the two datasets, consistent with
uncorrected intra-submap drift. Wavemap shows low F@10 but competitive KITTI
F@50, consistent with a 0.25\,m finest occupancy level.\looseness=-1

At 0.10\,m on 11 Kimera-Multi cases, WarpVox obtains 17.13/39.77/57.83 at
F@10/25/50 versus 17.21/39.68/57.12 for reintegration, while reducing core
time from 192.548 to 9.426\,s ($20.43\times$).
Table~\ref{tab:runtime_breakdown} separates association, target estimation,
deformation, topology processing, and TSDF reconstruction at both
resolutions.
Stage shares follow their workloads: LiDAR association searches
spherical-image neighbourhoods, and RGB-D target construction aggregates more
retained observations. Figure~\ref{fig:qualitative_ral} shows examples at 0.25\,m.

\subsection{Comparison with Deformation-Based Correction}
\label{sec:pgmo}

Kimera-PGMO, like WarpVox, propagates trajectory corrections to a fused map,
and, like ElasticFusion, deforms the surface through an embedded deformation
graph, which ties each mesh vertex to the pose at its timestamp; WarpVox ties
each surface region to the keyframes that observe it. Both correct the same
timestamped $8\,\mathrm{cm}$ Kimera-VIO pre-mesh with the same VIO
pre-correction and PGMO-optimized trajectories, PGMO through its official
\texttt{mesh\_trajectory\_deformer} tool~\cite{kimera_pgmo} and WarpVox
through Stages~1 -- 3, isolating the correction method.\looseness=-1

\begin{table}[t]
\centering
\caption{\textbf{PGMO corrected-surface comparison on ten sequences.}}
\label{tab:pgmo_full10}
\scriptsize
\setlength{\tabcolsep}{2.2pt}
\resizebox{\columnwidth}{!}{%
\begin{tabular}{lrrrrr}
\toprule
Method & F@10 (\%) $\uparrow$ & F@25 (\%) $\uparrow$ & F@50 (\%) $\uparrow$ & CD (cm) $\downarrow$ & Time (s) $\downarrow$ \\
\midrule
Kimera-VIO pre-mesh
& 4.680 & 14.094 & 26.277 & 309.6 & -- \\
Kimera-PGMO one-shot
& 8.639 & 23.875 & 42.318 & 179.0 & 8.231 \\
WarpVox Stage~1 -- 3
& 8.440 & 24.134 & 43.231 & 152.9 & 3.515 \\
\bottomrule
\end{tabular}}
\end{table}

WarpVox improves F@25/F@50 by $0.26/0.91$\,pp (Table~\ref{tab:pgmo_full10}) and lowers CD from 179.0\,cm
for one-shot PGMO, the stronger of its two modes (183.8\,cm online), to
152.9\,cm, while reducing corrected-surface core time by $2.34\times$. At
F@10, which approaches the $8\,\mathrm{cm}$ frontend-mesh resolution,
Kimera-PGMO is slightly better ($0.20$\,pp). With the same source mesh and
trajectories, WarpVox's gains over Kimera-PGMO are already present before TSDF
reconstruction, and the ablations (Section~\ref{sec:ablation}) suggest that
selecting and filtering compatible observations matters more than the precise
target-point calculation. Stage~4 then reconstructs an
$8\,\mathrm{cm}$ native TSDF from the mesh alone in $1.277$\,s, with F@25/F@50 of
$24.387/43.098\%$; this complete update ($4.792$\,s) is faster than PGMO's
surface correction alone (8.231\,s) and stays above it at F@25/F@50.

ElasticFusion~\cite{whelan2016elasticfusion} deforms its surfel map through
an embedded deformation graph driven by its own tracking. On TUM~\cite{sturm2012tum}
fr3/long\_office\_household, its own room-scale benchmark, it tracks at
1.80\,cm absolute trajectory error (ATE), with 62.77\% F@2 and 3.69\,cm CD; WarpVox reaches 72.13\% and
2.82\,cm. On the larger Kimera-Multi sequences, its tracking accumulates
a mean ATE of 115.8\,m, leaving its map at 1.98\% F@25. These experiments compare
complete systems with different trajectories: differences in tracking accuracy
also affect reconstruction, and the large Kimera-Multi tracking error does not
isolate the quality of ElasticFusion's deformation mechanism.\looseness=-1

\subsection{TSDF Consistency over Repeated Correction}
\label{sec:consistency}

\begin{figure}[t]
\centering
\includegraphics[width=\columnwidth]{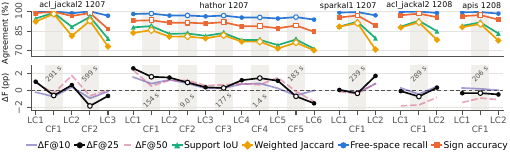}
\caption{\textbf{Repeated correction and fusion in five sequences (WarpVox only).} LC: after the correction at a loop closure; CF (grey): after continued fusion up to the next loop closure (duration shown). Top: volumetric agreement with reintegration; bottom: F-score difference $\Delta$F to reintegration.}
\label{fig:cycles}
\end{figure}

We follow the five multi-loop sequences of the ten through repeated
correction and continued fusion, with checkpoints after each correction and after
continued fusion up to the next loop closure (Fig.~\ref{fig:cycles}).
F-scores compare each map with the ground truth. The volumetric metrics
compare it with Voxblox reintegration of the same measurement history, as the
reference since no ground-truth TSDF exists. On a shared grid with
unallocated voxels at zero weight, they are support IoU over positive-weight
voxels, weighted Jaccard similarity $\sum\min(w,w_{\rm r})/\sum\max(w,w_{\rm r})$,
$w_{\rm r}$-weighted free-space recall over voxels with
${\Phi_{\rm r}>0.5s}$, and sign accuracy on common support outside the
$0.5s$ zero-level band.

At F@25, WarpVox differs from reintegration by $+0.50$\,pp after correction
and $-0.01$\,pp after continued fusion on average, with per-event differences
from $-1.48$ to $+2.55$\,pp after correction. Over the 15 post-correction
checkpoints, it averages 83.4\%, 80.1\%, 97.3\%, and 92.2\% on the four
volumetric metrics. Because the TSDF is rebuilt at each correction, support and weight agreement
can deteriorate across corrections (IoU and weighted Jaccard); free-space recall and sign
accuracy remain high.
Continued fusion with the same Voxblox update raises all four metrics in
every interval.

\subsection{Ablation Study}
\label{sec:ablation}
Table~\ref{tab:ablation} isolates one design choice at a time on one
loop-closure case from each of the ten sequences, at 0.25\,m.

\begin{table}[t]
\centering
\caption{\textbf{Ablation of Stages~1 -- 4 on ten Kimera-Multi cases.}}
\label{tab:ablation}
\scriptsize
\setlength{\tabcolsep}{2pt}
\resizebox{\columnwidth}{!}{%
\begin{tabular}{@{}lrrrrrr@{}}
\toprule
Variant & F@10 (\%) $\uparrow$ & F@25 (\%) $\uparrow$ & F@50 (\%) $\uparrow$ & S1 -- 2 (s) $\downarrow$ & S3 (s) $\downarrow$ & S4 (s) $\downarrow$ \\
\midrule
Full-mesh ARAP
  & 10.278 & 26.749 & 45.490 & -- & 3.323 & -- \\
Robust 60K QEM proxy
  & 10.277 & 26.717 & 45.436 & -- & 1.408 & -- \\
\addlinespace
Nearest-KF pose transport
  & 9.872 & 25.979 & 44.546 & 0.044 & -- & -- \\
Mesh-only TSDF
  & 9.982 & 26.400 & 45.068 & -- & -- & 0.098 \\
Source-supported TSDF (Final)
  & 10.155 & 26.616 & 45.392 & 0.480 & 1.408 & 0.186 \\
\bottomrule
\end{tabular}}
\parbox{\columnwidth}{\vspace{2pt}\scriptsize Times are listed only for the
stage under comparison. The upper block varies S3, stops before Stage~4, and
is scored on the ARAP surface; the lower varies S1 -- 2 and S4 against Final
and is scored on meshes re-extracted from the output TSDF.}
\end{table}

Nearest-KF moves each control by its closest keyframe's pose correction.
Observation-derived targets re-associate geometrically compatible keyframe
measurements with each vertex, then screen, weight,
and combine them (Eq.~\eqref{eq:target}). They improve all three F-scores over
this baseline, including 0.637\,pp at F@25, most of it from the
observations identified in Stage~1. Replacing only
their measured samples of Eq.~\eqref{eq:corrected_target} with each keyframe's
pose transport leaves WarpVox $0.042$\,pp ahead at F@25 on
average and in eight of ten cases (paired: $+0.07$, $-0.04$, $+0.08$, $+0.05$, $+0.05$, $+0.02$, $+0.07$, $-0.01$, $+0.04$, $+0.09$\,pp); removing the gate
and reliability screening drops F@10/25/50 to 8.93/25.49/45.29\%, below
nearest-keyframe transport at F@25. The robust 60K QEM proxy remains within 0.032\,pp
of full-mesh ARAP at F@25 while reducing Stage~3 time from 3.323 to
1.408\,s. Stage~4 keeps all three F-scores within 0.122\,pp of the robust
Stage~3 surface and improves F@25 by 0.216\,pp over mesh-only conversion, at
an additional cost of 0.088\,s. Varying the association, trimming, and Stage-3
thresholds one at a time changes mean F@25 by $-0.19$ to $+0.05$\,pp, and
$n_{\max}\in\{1,4,8,15\}$ by at most 0.019\,pp.

Beyond the stage ablation, reintegrating only the cached keyframes on the
same ten cases reaches $24.18/41.62$ at F@25/F@50 in $33.70$\,s, over an order
of magnitude longer than WarpVox, while remaining
$2.44/3.77$\,pp below it.

\noindent\textbf{Cross-representation 3DGS case study.}
Table~\ref{tab:gaussian_case} evaluates whether the observation-derived
correction transfers beyond TSDFs. We apply the same observation-derived
targets to a SplaTAM~\cite{keetha2024splatam} reconstruction based on 3D
Gaussian Splatting~\cite{kerbl2023gaussians}. This is a geometry-only
diagnostic: each Gaussian centre is displaced by the resulting ARAP
deformation; all appearance and optimization parameters remain fixed.

The centre-only correction approaches the corrected-pose rebuild at both
surface thresholds and in depth error, while taking 21\,s instead of
approximately 2\,h. PSNR and MS-SSIM
increase from 11.96 to 12.59 and from 0.512 to 0.526; LPIPS decreases
from 0.430 to 0.411. The same targets thus also correct a
Gaussian map.\looseness=-1

\begin{table}[t]
\centering
\caption{\textbf{Gaussian case study on one Kimera-Multi sequence.}}
\label{tab:gaussian_case}
\scriptsize
\setlength{\tabcolsep}{2.3pt}
\resizebox{\columnwidth}{!}{%
\begin{tabular}{lrrrr}
\toprule
Method & F@25 (\%) $\uparrow$ & F@50 (\%) $\uparrow$ & Depth L1 (cm) $\downarrow$ & Time $\downarrow$ \\
\midrule
SplaTAM pre-correction & 17.23 & 35.25 & 173.93 & -- \\
WarpVox & 23.12 & 40.59 & 142.54 & 21 s \\
SplaTAM corrected-rebuild & 23.25 & 41.01 & 141.37 & $\approx 2$ h \\
\bottomrule
\end{tabular}}
\end{table}

\section{Limitations}
\label{sec:limitations}
WarpVox targets static scenes and corrects the geometry already in the map:
later observations enter through continued fusion, and severe trajectory
failures remain recoverable by reintegration from the original measurements.
The keyframe cache grows with session length, at 2.1\,GiB on average for
RGB-D. Beyond the large-scale benchmarks evaluated
here, future work covers dynamic scenes, cache compaction, and longer
sessions with more loop closures.

\FloatBarrier
\section{Conclusion}
WarpVox corrects an active TSDF after loop closure without replaying the
complete frame history. Across RGB-D and LiDAR benchmarks, it remains close
to full reintegration with a $48\times$ mean speedup on RGB-D, and it corrects
the surface more accurately than Kimera-PGMO at F@25/F@50 and in Chamfer
distance, in less than half the time. The
resulting native Voxblox volume resumes fusion after a seconds-scale update
and supports later corrections, and the same targets also correct a Gaussian
map. Code and configurations will be released at \href{https://github.com/giltchcity/WarpVox}{github.com/giltchcity/WarpVox}.

\balance
\bibliographystyle{IEEEtran}
\AddToHook{para/end}[local-bibliography-lines]{%
  \looseness=0\relax
  \ifnum\value{enumiv}=7  \looseness=-1\relax\fi
  \ifnum\value{enumiv}=16 \looseness=-1\relax\fi
  \ifnum\value{enumiv}=42 \looseness=-1\relax\fi}
\bibliography{main,main_additional}

\begin{thebibliography}{10}
\providecommand{\url}[1]{#1}
\csname url@rmstyle\endcsname
\providecommand{\newblock}{\relax}
\providecommand{\bibinfo}[2]{#2}
\providecommand\BIBentrySTDinterwordspacing{\spaceskip=0pt\relax}
\providecommand\BIBentryALTinterwordstretchfactor{4}
\providecommand\BIBentryALTinterwordspacing{\spaceskip=\fontdimen2\font plus
\BIBentryALTinterwordstretchfactor\fontdimen3\font minus \fontdimen4\font\relax}
\providecommand\BIBforeignlanguage[2]{{%
\expandafter\ifx\csname l@#1\endcsname\relax
\typeout{** WARNING: IEEEtran.bst: No hyphenation pattern has been}%
\typeout{** loaded for the language `#1'. Using the pattern for}%
\typeout{** the default language instead.}%
\else
\language=\csname l@#1\endcsname
\fi
#2}}

\bibitem{10.1145/237170.237269}
B.~Curless and M.~Levoy, ``A volumetric method for building complex models from range images,'' in \emph{Proceedings of the 23rd Annual Conference on Computer Graphics and Interactive Techniques}, 1996, p. 303–312.

\bibitem{newcombe2011kinectfusion}
R.~A. Newcombe, S.~Izadi, O.~Hilliges, D.~Molyneaux, D.~Kim, A.~J. Davison, P.~Kohli, J.~Shotton, S.~Hodges, and A.~Fitzgibbon, ``{KinectFusion}: Real-time dense surface mapping and tracking,'' in \emph{IEEE International Symposium on Mixed and Augmented Reality (ISMAR)}, 2011, pp. 127--136.

\bibitem{10.1145/2508363.2508374}
M.~Nie\ss{}ner, M.~Zollh\"{o}fer, S.~Izadi, and M.~Stamminger, ``Real-time 3d reconstruction at scale using voxel hashing,'' \emph{ACM Trans. Graph.}, vol.~32, no.~6, Nov. 2013.

\bibitem{Oleynikova_2017}
H.~Oleynikova, Z.~Taylor, M.~Fehr, R.~Siegwart, and J.~Nieto, ``Voxblox: Incremental 3d euclidean signed distance fields for on-board mav planning,'' in \emph{2017 IEEE/RSJ International Conference on Intelligent Robots and Systems (IROS)}.\hskip 1em plus 0.5em minus 0.4em\relax IEEE, Sept. 2017, pp. 1366 -- 1373.

\bibitem{vizzo2022sensors}
I.~Vizzo, T.~Guadagnino, J.~Behley, and C.~Stachniss, ``{VDBFusion}: Flexible and efficient {TSDF} integration of range sensor data,'' \emph{Sensors}, vol.~22, no.~3, 2022.

\bibitem{ORBSLAM3_TRO}
C.~Campos, R.~Elvira, J.~J. G{\'o}mez, J.~M.~M. Montiel, and J.~D. Tard{\'o}s, ``{ORB-SLAM3}: An accurate open-source library for visual, visual-inertial and multi-map {SLAM},'' \emph{IEEE Transactions on Robotics}, vol.~37, no.~6, pp. 1874--1890, 2021.

\bibitem{5979949}
R.~Kümmerle, G.~Grisetti, H.~Strasdat, K.~Konolige, and W.~Burgard, ``G2o: A general framework for graph optimization,'' in \emph{2011 IEEE International Conference on Robotics and Automation}, 2011, pp. 3607--3613.

\bibitem{Cramariuc_2023}
A.~Cramariuc, L.~Bernreiter, F.~Tschopp, M.~Fehr, V.~Reijgwart, J.~Nieto, R.~Siegwart, and C.~Cadena, ``maplab 2.0 – a modular and multi-modal mapping framework,'' \emph{IEEE Robotics and Automation Letters}, vol.~8, no.~2, p. 520–527, Feb. 2023.

\bibitem{kimera_pgmo}
A.~Rosinol, A.~Violette, M.~Abate, N.~Hughes, Y.~Chang, J.~Shi, A.~Gupta, and L.~Carlone, ``Kimera: From {SLAM} to spatial perception with {3D} dynamic scene graphs,'' \emph{The International Journal of Robotics Research}, vol.~40, no. 12--14, pp. 1510--1546, 2021.

\bibitem{han2018flashfusion}
L.~Han and L.~Fang, ``{FlashFusion}: Real-time globally consistent dense {3D} reconstruction using {CPU} computing,'' in \emph{Robotics: Science and Systems (RSS)}, 2018.

\bibitem{reijgwart2020voxgraph}
V.~{Reijgwart}, A.~{Millane}, H.~{Oleynikova}, R.~{Siegwart}, C.~{Cadena}, and J.~{Nieto}, ``Voxgraph: Globally consistent, volumetric mapping using signed distance function submaps,'' \emph{IEEE Robotics and Automation Letters}, 2020.

\bibitem{whelan2016elasticfusion}
T.~Whelan, R.~F. Salas-Moreno, B.~Glocker, A.~J. Davison, and S.~Leutenegger, ``{ElasticFusion}: Real-time dense {SLAM} and light source estimation,'' \emph{The International Journal of Robotics Research}, vol.~35, no.~14, pp. 1697--1716, 2016.

\bibitem{sucar2021imap}
E.~Sucar, S.~Liu, J.~Ortiz, and A.~J. Davison, ``{iMAP}: Implicit mapping and positioning in real-time,'' in \emph{ICCV}, 2021, pp. 6229--6238.

\bibitem{zhu2022niceslam}
Z.~Zhu, S.~Peng, V.~Larsson, W.~Xu, H.~Bao, Z.~Cui, M.~R. Oswald, and M.~Pollefeys, ``{NICE-SLAM}: Neural implicit scalable encoding for {SLAM},'' in \emph{CVPR}, 2022, pp. 12\,786--12\,796.

\bibitem{liso2024loopy}
L.~Liso, E.~Sandstr{\"o}m, V.~Yugay, L.~Van~Gool, and M.~R. Oswald, ``Loopy-{SLAM}: Dense neural {SLAM} with loop closures,'' in \emph{CVPR}, 2024, pp. 20\,363--20\,373.

\bibitem{bruns2024neuralgraphmap}
L.~Bruns, J.~Zhang, and P.~Jensfelt, ``{Neural Graph Map}: Dense mapping with efficient loop closure integration,'' in \emph{Proceedings of IEEE/CVF Winter Conference on Applications of Computer Vision}, 2025, pp. 2900--2909.

\bibitem{ARAP_modeling:2007}
O.~Sorkine and M.~Alexa, ``As-rigid-as-possible surface modeling,'' in \emph{Proceedings of EUROGRAPHICS/ACM SIGGRAPH Symposium on Geometry Processing}, 2007, pp. 109--116.

\bibitem{reijgwart2023wavemap}
V.~Reijgwart, C.~Cadena, R.~Siegwart, and L.~Ott, ``Efficient volumetric mapping of multi-scale environments using wavelet-based compression,'' in \emph{Robotics: Science and Systems (RSS)}, 2023.

\bibitem{whelan2015kintinuous}
T.~Whelan, M.~Kaess, H.~Johannsson, M.~Fallon, J.~J. Leonard, and J.~McDonald, ``Real-time large-scale dense {RGB-D SLAM} with volumetric fusion,'' \emph{The International Journal of Robotics Research}, vol.~34, no. 4-5, pp. 598--626, 2015.

\bibitem{BMVC2017_158}
R.~Maier, R.~Schaller, and D.~Cremers, ``Efficient online surface correction for real-time large-scale {3D} reconstruction,'' in \emph{Proceedings of the British Machine Vision Conference (BMVC)}, 2017, pp. 158.1--158.12.

\bibitem{10.1145/1276377.1276478}
R.~W. Sumner, J.~Schmid, and M.~Pauly, ``Embedded deformation for shape manipulation,'' \emph{ACM Trans. Graph.}, vol.~26, no.~3, pp. 80 -- es, July 2007.

\bibitem{7298631}
R.~A. Newcombe, D.~Fox, and S.~M. Seitz, ``Dynamicfusion: Reconstruction and tracking of non-rigid scenes in real-time,'' in \emph{2015 IEEE Conference on Computer Vision and Pattern Recognition (CVPR)}, 2015, pp. 343--352.

\bibitem{8100064}
M.~Slavcheva, M.~Baust, D.~Cremers, and S.~Ilic, ``{KillingFusion}: Non-rigid {3D} reconstruction without correspondences,'' in \emph{CVPR}, 2017, pp. 5474--5483.

\bibitem{innmann2016volumedeform}
M.~Innmann, M.~Zollhöfer, M.~Nießner, C.~Theobalt, and M.~Stamminger, ``{VolumeDeform}: Real-time volumetric non-rigid reconstruction,'' in \emph{ECCV}, 2016, pp. 362--379.

\bibitem{10611269}
Y.~Mao, X.~Yu, Z.~Zhang, K.~Wang, Y.~Wang, R.~Xiong, and Y.~Liao, ``{NGEL-SLAM}: Neural implicit representation-based global consistent low-latency {SLAM} system,'' in \emph{IEEE International Conference on Robotics and Automation (ICRA)}, 2024, pp. 6952--6958.

\bibitem{keetha2024splatam}
N.~Keetha, J.~Karhade, K.~M. Jatavallabhula, G.~Yang, S.~Scherer, D.~Ramanan, and J.~Luiten, ``{SplaTAM}: Splat, track \& map {3D} gaussians for dense {RGB-D} {SLAM},'' in \emph{Proceedings of the IEEE/CVF Conference on Computer Vision and Pattern Recognition}, 2024.

\bibitem{kerbl2023gaussians}
B.~Kerbl, G.~Kopanas, T.~Leimkuehler, and G.~Drettakis, ``{3D} gaussian splatting for real-time radiance field rendering,'' \emph{ACM Transactions on Graphics}, vol.~42, no.~4, 2023.

\bibitem{zhu2025_loopsplat}
L.~Zhu, Y.~Li, E.~Sandström, S.~Huang, K.~Schindler, and I.~Armeni, ``Loopsplat: Loop closure by registering 3d gaussian splats,'' in \emph{International Conference on 3D Vision (3DV)}, 2025.

\bibitem{10.1145/37402.37422}
W.~E. Lorensen and H.~E. Cline, ``Marching cubes: A high resolution 3d surface construction algorithm,'' \emph{SIGGRAPH Comput. Graph.}, vol.~21, no.~4, pp. 163 -- 169, Aug. 1987.

\bibitem{rousseeuw1993mad}
P.~J. Rousseeuw and C.~Croux, ``Alternatives to the median absolute deviation,'' \emph{Journal of the American Statistical Association}, vol.~88, no. 424, p. 1273–1283, 1993.

\bibitem{rossignac1993vertexclustering}
J.~Rossignac and P.~Borrel, ``Multi-resolution {3D} approximations for rendering complex scenes,'' in \emph{Modeling in Computer Graphics}, 1993, pp. 455--465.

\bibitem{garland1997qem}
M.~Garland and P.~S. Heckbert, ``Surface simplification using quadric error metrics,'' in \emph{Proceedings of the 24th Annual Conference on Computer Graphics and Interactive Techniques}, 1997, pp. 209--216.

\bibitem{schoenemann1966procrustes}
P.~H. Sch{\"o}nemann, ``A generalized solution of the orthogonal procrustes problem,'' \emph{Psychometrika}, vol.~31, pp. 1--10, 1966.

\bibitem{yao2020welsch}
Y.~Yao, B.~Deng, W.~Xu, and J.~Zhang, ``Quasi-newton solver for robust non-rigid registration,'' in \emph{2020 IEEE/CVF Conference on Computer Vision and Pattern Recognition}, 2020, pp. 7597--7606.

\bibitem{10.1007/978-3-662-05105-4_2}
M.~Meyer, M.~Desbrun, P.~Schr{\"o}der, and A.~H. Barr, ``Discrete differential-geometry operators for triangulated 2-manifolds,'' in \emph{Visualization and Mathematics III}, 2003, pp. 35--57.

\bibitem{libigl}
\BIBentryALTinterwordspacing
A.~Jacobson, D.~Panozzo, \emph{et~al.}, ``libigl: A simple {C++} geometry processing library,'' 2018. [Online]. Available: \url{https://libigl.github.io/}
\BIBentrySTDinterwordspacing

\bibitem{10.1145/2601097.2601199}
I.~Wald, S.~Woop, C.~Benthin, G.~S. Johnson, and M.~Ernst, ``Embree: A kernel framework for efficient {CPU} ray tracing,'' \emph{ACM Trans. Graph.}, vol.~33, no.~4, 2014.

\bibitem{sumner2004deformationtransfer}
R.~W. Sumner and J.~Popovi{\'c}, ``Deformation transfer for triangle meshes,'' \emph{ACM Transactions on Graphics}, vol.~23, no.~3, pp. 399--405, 2004.

\bibitem{10342377}
Y.~Tian, Y.~Chang, L.~Quang, A.~Schang, C.~Nieto-Granda, J.~P. How, and L.~Carlone, ``Resilient and distributed multi-robot visual {SLAM}: Datasets, experiments, and lessons learned,'' in \emph{IEEE/RSJ International Conference on Intelligent Robots and Systems (IROS)}, 2023, pp. 11\,027--11\,034.

\bibitem{Geiger2013IJRR}
A.~Geiger, P.~Lenz, C.~Stiller, and R.~Urtasun, ``Vision meets robotics: The {KITTI} dataset,'' \emph{The International Journal of Robotics Research}, vol.~32, no.~11, pp. 1231--1237, 2013.

\bibitem{zhou2018open3dmodernlibrary3d}
Q.-Y. Zhou, J.~Park, and V.~Koltun, ``{Open3D}: {A} modern library for {3D} data processing,'' \emph{arXiv:1801.09847}, 2018.

\bibitem{sturm2012tum}
J.~Sturm, N.~Engelhard, F.~Endres, W.~Burgard, and D.~Cremers, ``A benchmark for the evaluation of {RGB-D} {SLAM} systems,'' in \emph{Proc. IEEE/RSJ Int. Conf. Intelligent Robots and Systems (IROS)}, 2012, pp. 573--580.

\end{thebibliography}
\RemoveFromHook{para/end}[local-bibliography-lines]

\end{document}